\pdfoutput=1
\PassOptionsToPackage{table}{xcolor}
\documentclass[11pt,letterpaper]{applemlr}
\usepackage{amsmath,amssymb,mathtools,xspace,enumitem,url}
\usepackage{longtable,array,tabularx,alltt,float,needspace}
\usepackage{fix-cm}
\usepackage{pifont}
\usepackage{adjustbox}
\usepackage{tikz}

\newcolumntype{Y}{>{\raggedright\arraybackslash}X}
\newcolumntype{C}{>{\centering\arraybackslash}X}
\newcolumntype{R}{>{\raggedleft\arraybackslash}X}
\definecolor{kblue}{HTML}{2369A8}
\definecolor{korange}{HTML}{D87525}
\definecolor{kpale}{HTML}{EEF5FA}
\definecolor{titlegray}{HTML}{F2F2F2}
\definecolor{titleink}{HTML}{1A1F29}
\definecolor{cmarkgreen}{HTML}{1E8E3E}
\definecolor{xmarkred}{HTML}{D93025}
\colorlet{rowtint}{kpale}
\colorlet{acc}{kblue}
\colorlet{acc2}{korange}
\colorlet{cvprblue}{kblue}

\hypersetup{
  colorlinks=true,
  linkcolor=kblue,
  citecolor=kblue,
  urlcolor=kblue,
  pdftitle={I-WAM: Data-Efficient In-Context Learning from Human Videos with Supervised Interaction Tokens},
  pdfauthor={Wenzhen Li, Haojian Huang, Chenxu Zhang, Xiaofang Wu, Pingrui Zhang, Yanrui Liu, Li Zhang, Dongfu Yin}
}

\newcommand{\method}{\texorpdfstring{\ifplainmethod I-WAM\else I-WAM\fi}{I-WAM}\xspace}
\newcommand{\D}{\mathcal{D}}
\newcommand{\ms}[2]{#1{\scriptsize\,$\pm$\,#2}}
\newcommand{\figonewidth}{\linewidth}
\newcommand{\figtwowidth}{\linewidth}
\newcommand{\figthreewidth}{\linewidth}

\newcommand{\cmark}{\textcolor{cmarkgreen}{\ding{51}}}
\newcommand{\xmark}{\textcolor{xmarkred}{\ding{55}}}

\makeatletter
\DeclareRobustCommand\onedot{\futurelet\@let@token\@onedot}
\def\@onedot{\ifx\@let@token.\else.\null\fi\xspace}
\def\eg{\emph{e.g}\onedot}

 \def\vs{\emph{vs}\onedot}

\makeatother

\titlespacing*{\section}{0pt}{1.85ex plus .4ex minus .2ex}{0.75ex}
\titlespacing*{\subsection}{0pt}{1.4ex plus .3ex minus .2ex}{0.55ex}
\titlespacing*{\subsubsection}{0pt}{1.2ex plus .3ex minus .2ex}{0.45ex}
\titlespacing*{\paragraph}{0pt}{0.8ex plus .25ex minus .15ex}{0.55em}

\AtBeginDocument{%
  \setlength{\abovedisplayskip}{6pt plus 2pt minus 2pt}%
  \setlength{\belowdisplayskip}{6pt plus 2pt minus 2pt}%
}
\newfloat{algorithm}{t}{loa}
\floatname{algorithm}{Algorithm}
\crefname{algorithm}{Algorithm}{Algorithms}
\Crefname{algorithm}{Algorithm}{Algorithms}
\setlist{itemsep=1.5pt, topsep=2pt, parsep=0pt}

\allowdisplaybreaks[1]


\newlength{\colw}
\AtBeginDocument{\setlength{\colw}{0.86\textwidth}}

\newcommand{\wideTabFont}{\scriptsize}
\newcommand{\wideTabSDFont}{\tiny}
\newcommand{\wideTabSep}{1.5pt}
\newcommand{\meanonly}{}

\newcommand{\pairtabs}[7][0.485]{%
  \begin{table}[t]
    \centering
    \captionsetup{justification=raggedright,singlelinecheck=false}
    \begin{minipage}[b]{#1\linewidth}
      \centering
      \caption{#2}\label{#3}
      #4
    \end{minipage}\hfill
    \begin{minipage}[b]{\dimexpr0.97\linewidth-#1\linewidth\relax}
      \centering
      \caption{#5}\label{#6}
      #7
    \end{minipage}
  \end{table}%
}

\makeatletter
\newcommand{\pairfigtab}[7][0.485]{%
  \begin{figure}[t]
    \centering
    \captionsetup{justification=raggedright,singlelinecheck=false}
    \begin{minipage}[t]{#1\linewidth}
      \vspace{0pt}\centering #2
      \caption{#3}\label{#4}
    \end{minipage}\hfill
    \begin{minipage}[t]{\dimexpr0.97\linewidth-#1\linewidth\relax}
      \vspace{0pt}\centering
      \@nameundef{caption@type@warning}%
      \captionof{table}{#5}\label{#6}
      #7
    \end{minipage}
  \end{figure}%
}

\newcommand{\pairtabfig}[7][0.485]{%
  \begin{table}[t]
    \centering
    \captionsetup{justification=raggedright,singlelinecheck=false}
    \begin{minipage}[t]{#1\linewidth}
      \vspace{0pt}\centering
      \caption{#2}\label{#3}
      #4
    \end{minipage}\hfill
    \begin{minipage}[t]{\dimexpr0.97\linewidth-#1\linewidth\relax}
      \vspace{0pt}\centering #5
      \@nameundef{caption@type@warning}%
      \captionof{figure}{#6}\label{#7}
    \end{minipage}
  \end{table}%
}
\makeatother

\newcommand{\urlproject}{https://primorlee.github.io/I-WAM/}
\newcommand{\urlcode}{https://github.com/primorLee/I-WAM}
\newcommand{\urlweights}{https://huggingface.co/wenqqqq/I-WAM}
\newcommand{\urldata}{https://huggingface.co/datasets/wenqqqq/I-WAM}

\newcommand{\linkicon}[1]{\raisebox{-0.22em}{\includegraphics[height=1.14em]{assets/icons/#1}}}

\newcommand{\projectlinks}{%
  \href{\urlproject}{\linkicon{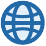}\hspace{0.32em}\sffamily\fontseries{b}\selectfont Project Page}\hspace{1.45em}%
  \href{\urlcode}{\linkicon{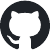}\hspace{0.32em}\sffamily\fontseries{b}\selectfont Code}\hspace{1.45em}%
  \href{\urlweights}{\linkicon{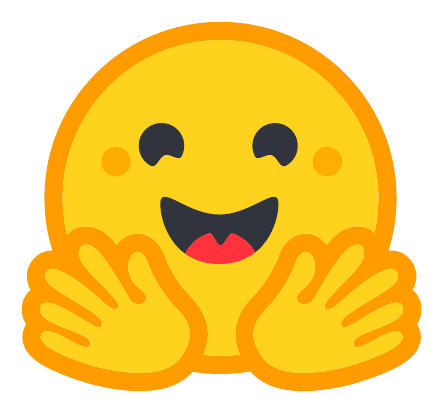}\hspace{0.32em}\sffamily\fontseries{b}\selectfont Weights}\hspace{1.45em}%
  \href{\urldata}{\linkicon{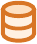}\hspace{0.32em}\sffamily\fontseries{b}\selectfont Data}}

\newcommand{\leadicon}{\raisebox{-0.05em}{\includegraphics[height=0.92em]{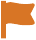}}}
\renewcommand\authorformat[2][]{\mbox{\sffamily\fontseries{b}\selectfont #2\textsuperscript{#1}}}
\author[1,*]{Wenzhen Li}
\author[2,3,*,\leadicon]{Haojian Huang}
\author[4]{Chenxu Zhang}
\author[5]{Xiaofang Wu}
\author[6]{Pingrui Zhang}
\author[7]{Yanrui Liu}
\author[8,\textdagger]{Li Zhang}
\author[9,\textdagger]{Dongfu Yin}

\renewcommand{\mymaketitle}{%
  \begin{tcolorbox}[enhanced,frame hidden,colback=titlegray,arc=12pt,
    left=12pt,right=12pt,top=8pt,bottom=8.5pt,before skip=0pt,after skip=5pt]
    \setlength{\parindent}{0pt}\setlength{\parskip}{0pt}
    \begin{minipage}[c]{0.79\linewidth}
      \raggedright\sffamily\fontseries{eb}\fontsize{17.5}{21.5}\selectfont\color{titleink}%
      \raisebox{-0.01em}{\includegraphics[height=0.64em]{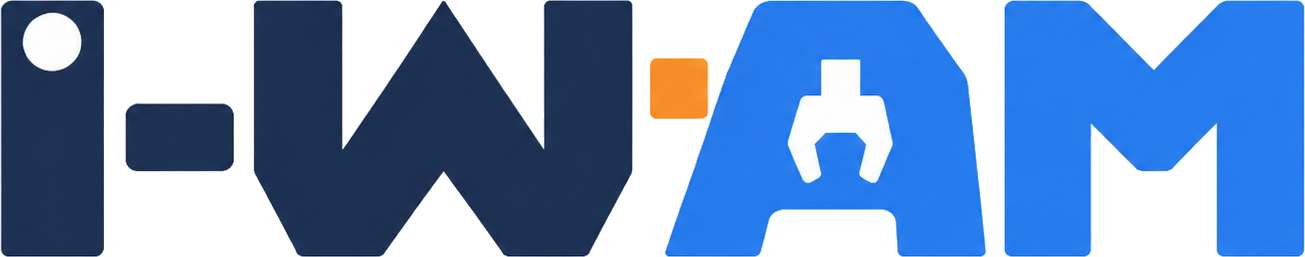}}\hspace{0.05em}\flatroundbox[1.04][0.83]{:} \flatroundwrap[1.04][0.83]{Data-Efficient In-Context Learning from Human Videos with Supervised Interaction Tokens}
    \end{minipage}\hfill
    \begin{minipage}[c]{0.19\linewidth}
      \centering
      \includegraphics[width=\linewidth]{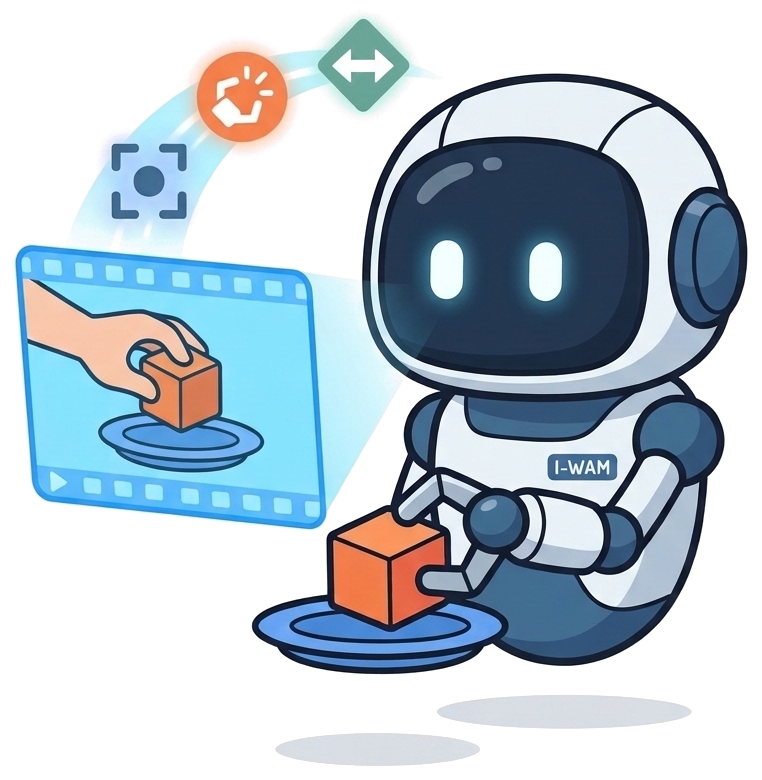}
    \end{minipage}\par\vspace{6pt}
    {\raggedright\fontsize{10}{12.6}\selectfont\authorlist\par}
    \vspace{4.5pt}
    {\raggedright\sffamily\color{fgcolor}\fontsize{8.5}{11}\selectfont
      \textsuperscript{1}University of Macau\quad
      \textsuperscript{2}The University of Hong Kong\quad
      \textsuperscript{3}The Hong Kong University of Science and Technology (GZ)\quad
      \textsuperscript{4}Imperial College London\quad
      \textsuperscript{5}Hunan University\quad
      \textsuperscript{6}Fudan University\quad
      \textsuperscript{7}Southern University of Science and Technology\quad
      \textsuperscript{8}The Hong Kong Polytechnic University\quad
      \textsuperscript{9}Guangdong Laboratory of Artificial Intelligence and Digital Economy (SZ)\par
      \vspace{2pt}
      \textsuperscript{*}Equal contribution\qquad
      \textsuperscript{\textdagger}Corresponding author\qquad
      \textsuperscript{\leadicon}\,Project lead\par}
    \vspace{5pt}
    {\sffamily\fontsize{9.4}{11.5}\selectfont\projectlinks\hfill{\color{fgcolor!75}December 2026}\par}
    \vspace{5pt}
    {\fontsize{9.0}{10.9}\selectfont\abstractlist\par}
  \end{tcolorbox}
  \FloatBarrier
}

\abstract{In-context robot imitation asks a policy to perform the manipulation task shown in a single human video within its own workspace, without updating weights at test time. Current world action models condition directly on raw human videos and infer the demonstrated interactions only indirectly through future-frame and action losses, which forces them to rely on large robot pretraining corpora and extensive human-robot paired datasets. We introduce \method, a world action model that supervises these interactions explicitly. Given a human demonstration, \method extracts structured tokens covering the \emph{interaction region} (hand and object locations and appearances), \emph{interaction state} (binary hand opening), and \emph{interaction relation} (pairwise relative positions and their temporal changes). Each token group is trained with a dedicated auxiliary head using labels generated automatically from paired recordings, requiring no manual annotation. Conditioned on these global tokens together with progress-aligned local demonstration frames, the world model predicts robot dynamics and decodes closed-loop actions. To encourage reliance on cross-embodiment prompts, we use a progressive training schedule that transitions from robot to human prompts, masks the demonstrator's hand, up-weights contact regions, and swaps demonstrations across target locations, so deployment requires only a single human RGB video. Main training uses $\sim$4.4K paired human-robot videos with no extra robot trajectories. After shared platform-specific post-training, \method achieves 51.7\% success on unseen RoboTwin~2.0 tasks prompted by recorded human videos; removing interaction supervision lowers success by 18.4 points, with larger drops as paired data shrinks. On a physical robot, \method reaches 57.4\% average success across 10 unseen manipulation tasks.}

\begin{document}
\maketitle

\begingroup
\setlength{\intextsep}{5pt}
\begin{figure}[H]
\centering
\includegraphics[width=\figonewidth]{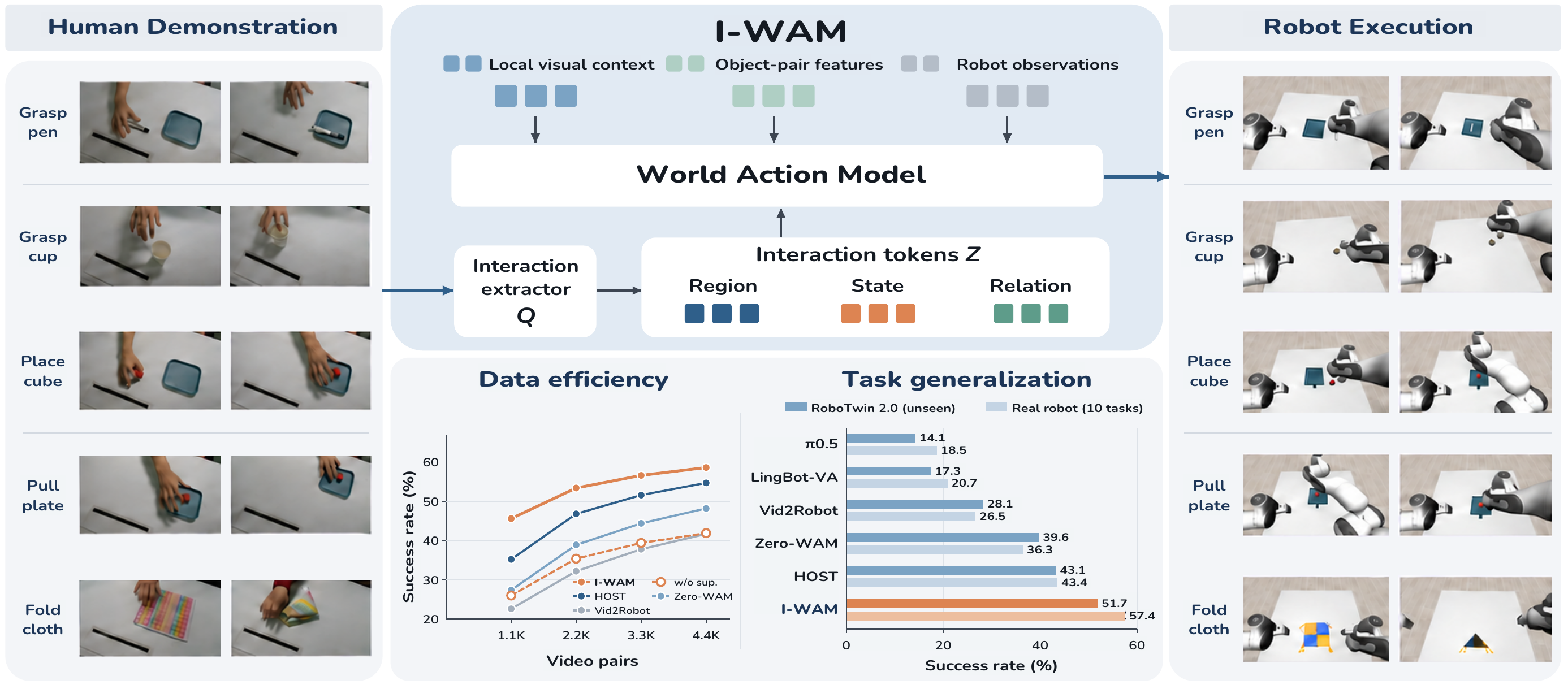}
\captionsetup{font=footnotesize,skip=4pt}
\caption{\textbf{Overview of \method.} Given a single human RGB demonstration video, \method extracts explicitly supervised interaction tokens (region, state, and relation) to condition a frozen video world action model, enabling closed-loop robot execution in novel scenes with fixed parameters. \textbf{Bottom:} benchmark success across paired training data scales (left), alongside cross-task generalization on unseen RoboTwin~2.0 tasks and physical execution across 10 real-robot tasks (right).}
\label{fig:teaser}
\end{figure}
\endgroup
\clearpage

\section{Introduction}
\label{sec:intro}

Humans routinely teach manipulation skills by demonstrating them once.
Giving a robot the same ability, so that it can watch a single video of a person completing a task and execute it in its own workspace without per-task data collection or fine-tuning, requires more than reaching a plausible goal configuration.
The robot must also preserve the demonstrated procedure.
Placing a cube on a plate and then pulling the plate leaves the same final tabletop arrangement as pulling the plate before placing the cube, yet a faithful imitator must follow whichever sequence was shown.

Existing approaches fall short of data-efficient, closed-loop imitation from a single human video (\cref{tab:compare}).
Training-free trajectory replay methods~\cite{ditto,orion} transfer estimated object motions open-loop, so small detection or tracking errors carry directly into execution failures.
In-context robot prompt policies~\cite{icrt,instantpolicy,kat,roboprompt,iclrobots2026} adapt closed-loop with frozen weights, but expect teleoperated trajectories from the same robot with explicit action labels rather than bare-hand human videos.
Recent human-video world action models~\cite{host,zerowam} bridge the embodiment gap in pixel space, yet provide no explicit supervision over which object is manipulated, when grasping or releasing occurs, or how spatial relations evolve over time.
Because pixel-prediction losses distribute capacity across background appearance and embodiment differences rather than isolating these sparse task-defining events, learning them implicitly demands very large robot or paired datasets (\cref{tab:compare}).

Instead of relying on pixel prediction to discover these cues implicitly, we supervise them directly.
We present \textbf{\method} (\cref{fig:teaser}), which parses a human demonstration into structured interaction tokens across three groups: \emph{interaction region} (where hands and objects are and what they look like), \emph{interaction state} (whether each hand is open or closed), and \emph{interaction relation} (pairwise relative positions among hands and objects and how they change over time).
Training-only prediction heads supervise each group from labels produced automatically by off-the-shelf segmentation and tracking models together with paired robot gripper states.
Conditioned on these global tokens and progress-aligned local demonstration frames, a video world model predicts robot dynamics and decodes closed-loop actions.
Because the visual mismatch between human hands and robot grippers often causes models to ignore cross-embodiment prompts, we train progressively: transitioning prompts from robot to human videos, masking the demonstrator's hand, up-weighting contact zones, and swapping demonstrations across target locations.
With these components, \method completes main training on $\sim$4.4K paired human-robot videos and no additional robot trajectories.

To test whether a policy actually attends to the prompt rather than guessing from scene objects, we build a simulated benchmark of 8 tasks across five evaluation splits: \emph{seen} tasks under novel layouts, plus four splits that cannot be solved without reading the demonstration, namely held-out \emph{new order}, held-out \emph{new combination} (both excluded from training), \emph{new target}, and \emph{shuffled order}.
Alongside task success rate, we measure step-order accuracy and evaluate \method on unseen RoboTwin~2.0 tasks and a physical robot using newly recorded human videos.
Our main contributions are:
\begin{itemize}
  \item \textbf{Structured interaction tokens.} We factorize human demonstrations into region, state, and relation tokens supervised by isolated training-only heads using labels derived automatically from paired human-robot videos.
  \item \textbf{Prompted world action modeling.} We condition a frozen video world model on global interaction tokens and progress-aligned local frames under a progressive curriculum, enabling closed-loop deployment from one human RGB video with fixed parameters.
  \item \textbf{Empirical validation.} Removing interaction supervision drops demonstration-following success by 16.7 points and order accuracy by 13.7 points (widening to 19.7 points at 25\% data), while omitting demonstration swapping lowers \emph{new target} success from 66.0\% to 52.0\%.
\end{itemize}

\begin{table}[t]
  \centering
  \caption{\textbf{Comparison with related imitation and world action models (WAMs).} Demo Inter.\ Sup.: explicit supervision of regions, hand state, and entity relations. H-R/R-R: human-robot/robot-robot. \mbox{I-WAM} counts main training only; see \cref{sec:exp_setup} for shared post-training.}
  \label{tab:compare}
  \fontsize{7.8}{9.4}\selectfont
  \setlength{\tabcolsep}{2.8pt}
  \renewcommand{\arraystretch}{1.01}
  \begin{tabularx}{\linewidth}{lcccccY}
    \toprule
    Method / Paradigm & \shortstack{Human\\RGB} & \shortstack{Closed-\\Loop} & \shortstack{World\\Model} & \shortstack{Progress\\Context} & \shortstack{Demo Inter.\\Sup.} & Paired / Extra Training Data \\
    \midrule
    Trajectory replay~\cite{ditto,orion} & \cmark & \xmark & \xmark & \xmark & \xmark & Training-free (open-loop replay) \\
    Robot prompt policies~\cite{icrt,instantpolicy,kat,roboprompt} & \xmark & \cmark & \xmark & \xmark & \xmark & Same-robot action trajectories \\
    Language / scene WAMs~\cite{lingbotva,aim,maskwam} & \xmark & \cmark & \cmark & \xmark & \xmark & Robot trajectories + text instructions \\
    Vid2Robot~\cite{vid2robot} & \cmark & \cmark & \xmark & \xmark & \xmark & $\sim$20K H-R + 360K R-R pairs \\
    Zero-WAM~\cite{zerowam} & \cmark & \cmark & \cmark & \xmark & \xmark & 74.2K synthesized H-R pairs \\
    HOST~\cite{host} & \cmark & \cmark & \cmark & \cmark & \xmark & 5,847 H-R pairs + 190K robot trajs. \\
    \midrule
    \rowcolor{rowtint}
    \textbf{\method (Ours)} & \cmark & \cmark & \cmark & \cmark & \cmark & \textbf{$\sim$4.4K H-R pairs (main training)} \\
    \bottomrule
  \end{tabularx}
\end{table}

\section{Related work}
\label{sec:related}

\paragraph{In-context imitation for robots.}
\emph{Prompt policies} map a demonstration prompt and current robot observations directly to actions~\cite{oneshotil,icrt,instantpolicy,iclrobots2026}, with recent extensions exploring action tokenizers, visual and video reasoning traces, and prompt compression~\cite{actiontokenizericil,iclvisualreasoning,jedi,ffr}; however, most assume robot demonstrations with explicit actions.
\emph{Language and vision-language models as in-context learners} extrapolate text-serialized keypoints, object poses, and actions~\cite{kat,roboprompt,dependeval}, or operate as reasoning, coding, and world-action agents that orchestrate perception tools and modular skills~\cite{gptpolicy,roboharnessk1,kard2026,worldactionagent,racap,roboaware,embodiedagentarena}.
Although training-free, these approaches rely on external perception pipelines to convert continuous scenes into discrete symbols.
Other lines of work learn in-context policies from unstructured human play videos~\cite{mimicdroid} or adapt a subset of parameters at test time~\cite{robottt}.
By contrast, \method prompts a fixed-weight world action model with a single raw human RGB video to generate closed-loop actions from current robot observations.

\paragraph{Learning manipulation from human videos.}
\emph{Explicit intermediate guidance} extracts embodiment-agnostic representations to replay directly or to condition downstream policies, including single-demonstration object motion~\cite{ditto,orion,tdv}, point tracks and optical flow~\cite{track2act,atm,generalflow,im2flow2act,rttrajectory,motiontracks}, retargeted hand motion~\cite{okami,demodiffusion,phantom,egomimic}, latent plans~\cite{mimicplay}, and visual affordances~\cite{vrb,affordanceharness}.
Because these methods depend on accurate test-time estimation, perception errors and physical visual stress transfer directly into execution failures~\cite{robostressbench}.
\emph{Raw-video conditioning} instead learns cross-embodiment correspondence end-to-end from paired corpora~\cite{bcz,xskill,vid2robot,rhyme,vivla,cappro,gen2act,human2robot}, avoiding brittle extraction pipelines at high data cost (roughly 20K human-robot and 360K robot-robot pairs in Vid2Robot, and $\sim$890K synthesized pairs in ViVLA).
\emph{Human-video world action models} extend this paradigm onto pretrained video generators: HOST~\cite{host} trains on 190K robot trajectories plus 5,847 paired videos, Zero-WAM~\cite{zerowam} uses 74.2K synthesized pairs, WATCH~\cite{watch} scales to $\sim$11M human video pairs, and JEV-WAM~\cite{jevwam} bridges the embodiment gap in an action-space virtual-gripper representation with closed-loop VLM segment selection.
Without direct supervision on manipulated objects, hand states, and inter-entity relations, these models rely heavily on data scale.
\method keeps raw RGB inputs while explicitly supervising interaction semantics during main training on $\sim$4.4K pairs, without additional robot trajectories.

\paragraph{World action models and intermediate supervision.}
World action models combine future video and action prediction atop large-scale video pretraining~\cite{unipi,gr1,gr2,vpp,uva,uwm,lingbotva,cosmospolicy,genieenvisioner,videovla,dreamzero,motus,wamsurvey,worldactionagent}.
Most condition on language instructions~\cite{macsurvey}, and several, like \method, decode actions directly without generating future frames at test time~\cite{uva}.
To strengthen visual grounding, \emph{representation alignment} methods match internal features to pretrained visual encoders~\cite{repa,videorepa,geometryforcing,rgf,tuned} or co-predict scene depth~\cite{tesseract,sawam}, while \emph{task-specific targets} supervise contact maps~\cite{aim}, object masks~\cite{maskwam}, affordances~\cite{affordancewam}, dynamic regions~\cite{dreamvla2025}, or interaction cues~\cite{last05}, or re-weight losses around contact zones~\cite{dcwam}.
All of these methods supervise targets within the \emph{robot's execution scene} under language prompts.
Among demonstration-conditioned and stateful models, SeeTraceAct~\cite{seetraceact} predicts future end-effector traces, while Zeva~\cite{zeva} and recent stateful or dynamic spatial benchmarks~\cite{worldlines,evoempirbench,puzzlemixescape2026} study tracking interaction history across changing scenes.
\method instead supervises a structured representation of the \emph{human demonstration itself} (region, state, and relations) using automated labels, providing explicit interaction supervision inside a human-video-conditioned world action model.

\section{Method}
\label{sec:method}

\subsection{Problem setup}
\label{sec:setup}

\begin{figure}[t]
  \centering
  \includegraphics[width=\figtwowidth]{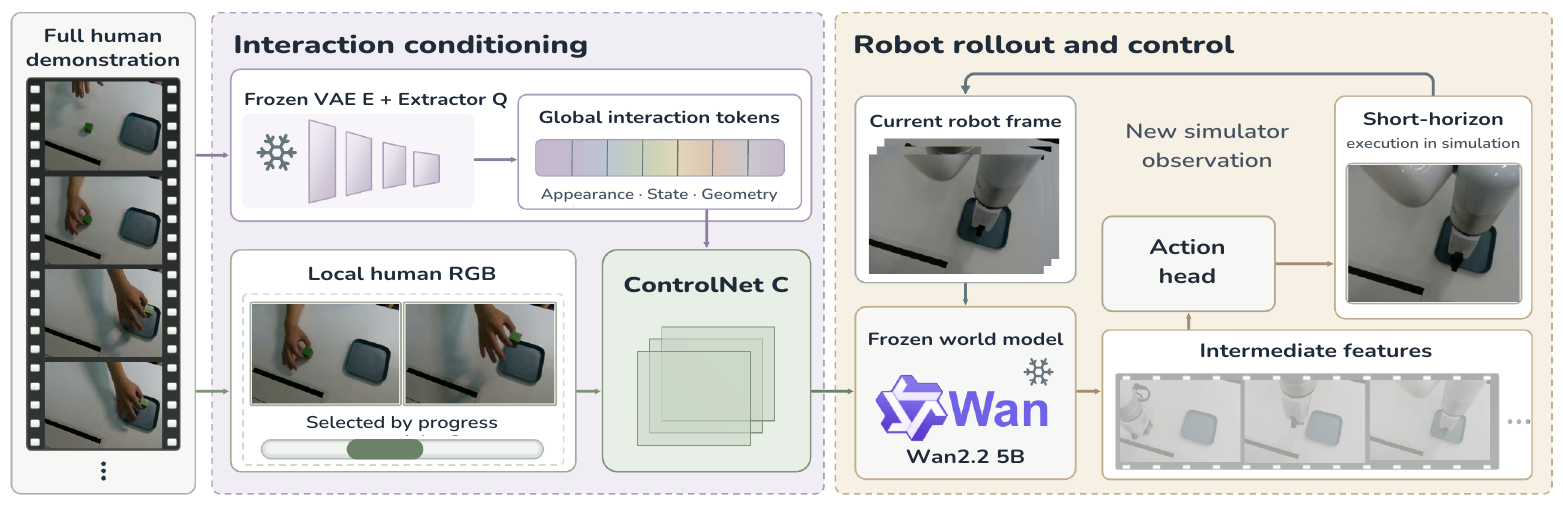}
  \caption{\textbf{Inference with \method.} Extractor $Q$ maps the full human video to global tokens $Z$. Progress selects local frames (shown before hand masking). Both conditions enter the control branch $C$; intermediate features feed the action head without generating future RGB frames (faded).}
  \label{fig:infer}
\end{figure}

Given a single human demonstration video $D$ and robot observations $O_t$ up to step $t$, our goal is to predict upcoming robot actions that complete the demonstrated task in the robot's own scene with fixed test-time parameters.
During training, we assume paired human and robot recordings of matching tasks.
\method consists of three coupled components (\cref{fig:infer}): an extractor $Q$ that encodes $D$ into structured interaction tokens $Z$, a conditioned video world model, and a lightweight action head operating on intermediate world-model features.

\subsection{Interaction representation learning}
\label{sec:tokens}

\begin{table}[t]
  \centering
  \caption{\textbf{Interaction tokens at step $\tau$.} All tokens enter the world model; the five prediction heads are used only in training.}
  \label{tab:tokens}
  \small
  \setlength{\tabcolsep}{7pt}
  \renewcommand{\arraystretch}{1.04}
  \begin{tabularx}{\linewidth}{@{}lllYl@{}}
    \toprule
    Group & Token & Count & Supervision target & Loss \\
    \midrule
    Region & localization $\ell_{\tau i}$ & 1 per entity & entity region mask $M_{\tau i}$ & BCE + Dice \\
    Region & appearance $A_{\tau i}$ & 3 per entity & mean region VAE feature $\bar{f}_{\tau i}$ & $\ell_2$ regression \\
    State & hand opening $g_{\tau h}$ & 1 per hand & binary open/closed $y_{\tau h}$ & BCE \\
    Relation & relative position $r_{\tau ij}$ & 1 per pair & centroid offset $d_{\tau ij}$ & Smooth-$\ell_1$ \\
    Relation & relative change $u_{\tau ij}$ & 1 per pair & offset change $\Delta d_{\tau ij}$ & Smooth-$\ell_1$ \\
    \bottomrule
  \end{tabularx}
\end{table}

\paragraph{Structured interaction tokens.}
We describe a manipulation interaction by its participating entities, hand states, and pairwise spatial relations over time.
Implemented as a 4-layer Transformer over frozen video-VAE features $F_\tau$, the extractor $Q$ produces a fixed token set $Z_\tau$ at each sampled step $\tau$ (\cref{tab:tokens}), yielding $Z = \{Z_\tau\}_{\tau}$ across the demonstration:
\begin{equation}
  Z_\tau = \Big(\underbrace{\{\ell_{\tau i}, A_{\tau i}\}_{i=1}^{M}}_{Z_{\mathrm{reg},\tau}},\, \underbrace{\{g_{\tau h}\}_{h=1}^{N_h}}_{Z_{\mathrm{state},\tau}},\, \underbrace{\{r_{\tau ij}, u_{\tau ij}\}_{i < j}}_{Z_{\mathrm{rel},\tau}}\Big).
  \label{eq:tokens}
\end{equation}
Here $Z_{\mathrm{reg},\tau}$ assigns one localization token $\ell_{\tau i}$ and three appearance tokens $A_{\tau i}$ to each entity slot $i$; $Z_{\mathrm{state},\tau}$ assigns one binary opening token $g_{\tau h}$ to each hand (or gripper, never objects); and $Z_{\mathrm{rel},\tau}$ assigns a relative-position token $r_{\tau ij}$ and a relative-change token $u_{\tau ij}$ to every entity pair $(i,j)$.
Using $M=6$ entity slots, single-hand videos contain $N_h=1$ hand and up to $5$ objects ($55$ tokens per step), whereas bimanual videos contain $N_h=2$ hands and up to $4$ objects ($56$ tokens, where inter-hand relation tokens capture bimanual coordination).
Unused object slots have their individual and pairwise supervision losses masked out, while still entering the world model.

\begin{figure}[t]
  \centering
  \includegraphics[width=\figthreewidth]{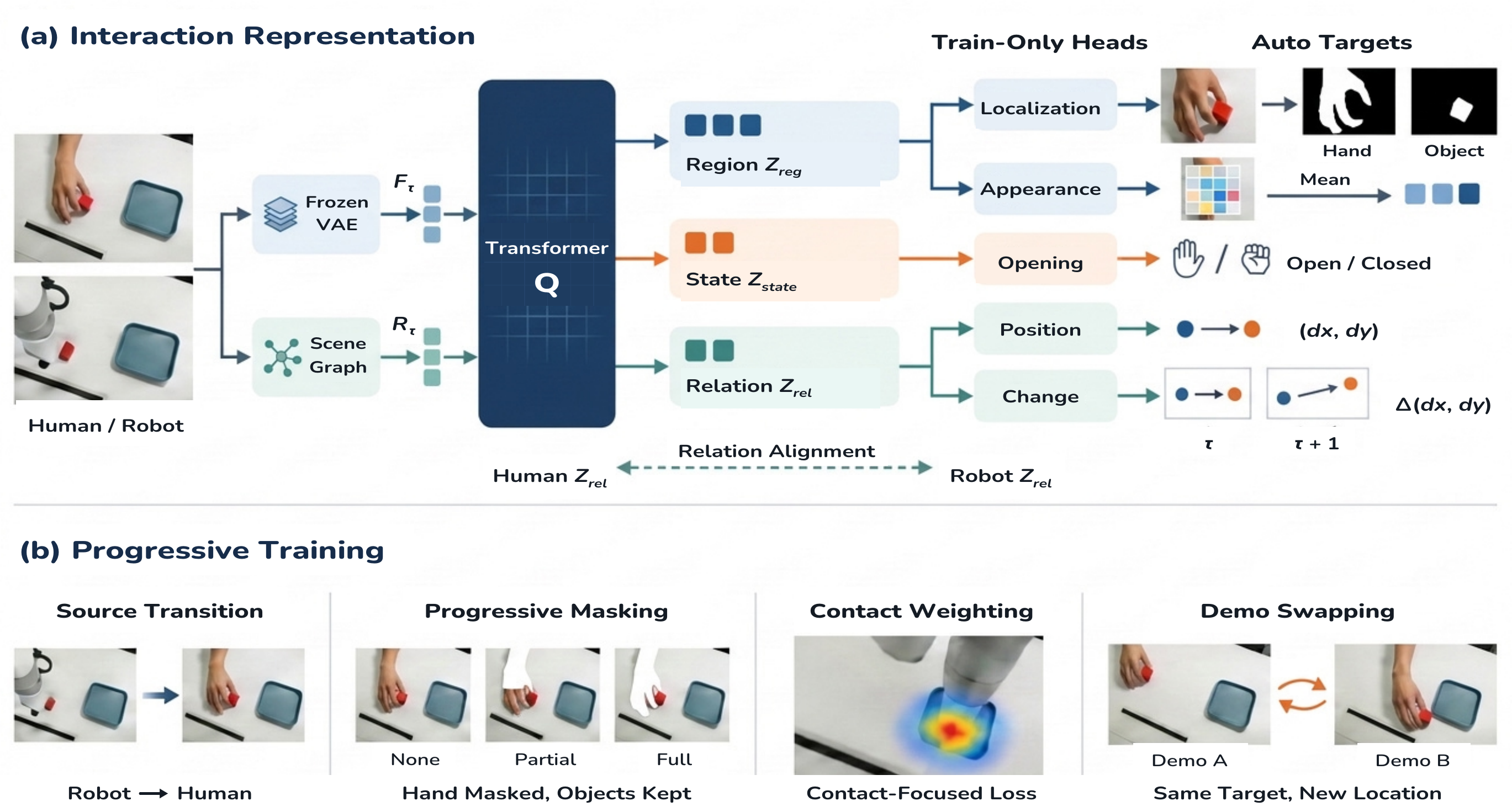}
  \caption{\textbf{Training \method.} \textbf{(a) Interaction representation:} prediction heads learn from automated targets; alignment pairs human and robot relation tokens. \textbf{(b) Progressive training:} four mechanisms encourage reliance on the demonstration. Full hand masking retains the held objects and scene.}
  \label{fig:train}
\end{figure}

\paragraph{Explicit supervision signals.}
During training, five separate heads (\cref{fig:train}a) predict the targets listed in \cref{tab:tokens} solely from their corresponding tokens, grounding each token group before all heads are discarded at inference.
Off-the-shelf recognition, detection, and tracking models~\cite{rampp,gdino,sam2} automatically extract per-frame masks $M_{\tau i}$ matched to the slots of $Q$.
From these masks we compute the stop-gradient mean region feature $\bar{f}_{\tau i}$, the image-normalized centroid offset $d_{\tau ij}$ (from mask centroids $c_{\tau i} \in [0,1]^2$), and its temporal difference $\Delta d_{\tau ij}$:
\begin{align}
  \bar{f}_{\tau i} &= \operatorname{sg}\!\left(\frac{\sum_{u} M_{\tau i}(u)\,F_\tau(u)}{\sum_{u} M_{\tau i}(u)}\right), \label{eq:app_target} \\
  d_{\tau ij} &= c_{\tau j} - c_{\tau i}, \qquad \Delta d_{\tau ij} = d_{\tau+1,ij} - d_{\tau ij}. \label{eq:rel_target}
\end{align}
Binary hand opening $y_{\tau h} \in \{0,1\}$ is read directly from the paired robot gripper state at the temporally aligned step.
Averaging over active entity, hand, and pair sets $(\mathcal{V}, \mathcal{H}, \mathcal{P})$, the five head predictions $(\hat{M}_{\tau i}, \hat{f}_{\tau i}, \hat{g}_{\tau h}, \hat{d}_{\tau ij}, \widehat{\Delta d}_{\tau ij})$ minimize
\begin{alignat}{2}
  \mathcal{L}_{\mathrm{loc}} &= \mathbb{E}_{(\tau,i)\in\mathcal{V}}\big[\ell_{\mathrm{bce}}(\hat{M}_{\tau i}, M_{\tau i}) + \ell_{\mathrm{dice}}(\hat{M}_{\tau i}, M_{\tau i})\big], &\quad
  \mathcal{L}_{\mathrm{app}} &= \mathbb{E}_{(\tau,i)\in\mathcal{V}}\big[\|\hat{f}_{\tau i} - \bar{f}_{\tau i}\|_2^2\big], \nonumber \\
  \mathcal{L}_{\mathrm{state}} &= \mathbb{E}_{(\tau,h)\in\mathcal{H}}\big[\ell_{\mathrm{bce}}(\hat{g}_{\tau h}, y_{\tau h})\big], &\quad
  \mathcal{L}_{\mathrm{pos}} &= \mathbb{E}_{(\tau,i,j)\in\mathcal{P}}\big[\ell_{\mathrm{s1}}(\hat{d}_{\tau ij}, d_{\tau ij})\big], \nonumber \\
  \mathcal{L}_{\mathrm{chg}} &= \mathbb{E}_{(\tau,i,j)\in\mathcal{P}}\big[\ell_{\mathrm{s1}}(\widehat{\Delta d}_{\tau ij}, \Delta d_{\tau ij})\big], &\quad
  \mathcal{L}_Q &= \mathcal{L}_{\mathrm{loc}} + \mathcal{L}_{\mathrm{app}} + \mathcal{L}_{\mathrm{state}} + \mathcal{L}_{\mathrm{pos}} + \mathcal{L}_{\mathrm{chg}}, \label{eq:loss_q}
\end{alignat}
where $\ell_{\mathrm{bce}}$, $\ell_{\mathrm{dice}}$, and $\ell_{\mathrm{s1}}$ denote binary cross-entropy, Dice, and Smooth-$\ell_1$ losses, respectively.

\paragraph{Human-robot temporal correspondence.}
Transferring gripper-opening labels, supervising progress (\cref{sec:wm}), and aligning cross-embodiment tokens all require mapping each human frame $\tau$ to a corresponding robot step $\phi(\tau)$.
H2R~\cite{human2robot} records both streams synchronously.
For asynchronous RH20T~\cite{rh20t} and simulated pairs, we train an offline aligner on H2R using temporal cycle consistency~\cite{tcc} and differentiable dynamic time warping~\cite{smoothdtw}, keeping only correspondences that pass a cycle-consistency check.
This aligner is used strictly during training; at deployment, progress is predicted online by the model itself.

\paragraph{End-effector relation alignment.}
We also pass robot views $O_t$ through $Q$ under $\mathcal{L}_Q$ (denoting human and robot token sets by $Z^{\mathrm{H}}$ and $Z_t^{\mathrm{R}} = Q(O_t)$), treating single or dual grippers analogously to human hands.
Because human hands and robot grippers differ markedly in appearance, we align only their relational geometry rather than their appearance tokens, pulling human ($\mathrm{H}$) and robot ($\mathrm{R}$) relation tokens together at aligned steps $\phi(\tau)$:
\begin{equation}
  \mathcal{L}_{\mathrm{align}} = \mathbb{E}_{(\tau,i,j)\in\mathcal{P}}\Big[\bigl\|r_{\tau ij}^{\mathrm{H}} - r_{\phi(\tau),ij}^{\mathrm{R}}\bigr\|_2^2 + \bigl\|u_{\tau ij}^{\mathrm{H}} - u_{\phi(\tau),ij}^{\mathrm{R}}\bigr\|_2^2\Big].
  \label{eq:loss_align}
\end{equation}
Aligning relations while leaving appearance unaligned decouples embodiment-invariant task geometry from visual domain differences, mapping human demonstrations into the robot's relational coordinate space.

\paragraph{Object-pair features.}
To complement continuous 2D centroid offsets with discrete spatial predicates (\eg, \emph{on} or \emph{inside}), a frozen scene-graph encoder~\cite{relateanything} extracts pairwise features $R_\tau$ (forming $R = \{R_\tau\}_\tau$) fed into $Q$ and, after projection, into the world model.

\subsection{World action model conditioning}
\label{sec:wm}

\method builds on Wan2.2-TI2V-5B~\cite{wan}, taking multi-view robot observations from the past $1$\,s to predict the next $4$\,s (\cref{fig:infer}).
The backbone stays frozen except for rank-$16$ LoRA adapters, while $10$ evenly spaced blocks are duplicated into a control branch $C$ injected through zero-initialized residuals~\cite{vace}.
Demonstration information enters $C$ through both global and local conditioning streams constructed from \cref{sec:tokens}.

\paragraph{Global condition and progress weighting.}
All unmasked demonstration tokens $Z^{\mathrm{H}}$ across the demonstration, together with projected object-pair features $R$, enter $C$ via zero-initialized cross-attention to summarize the full task trajectory.
Tokens at step $\tau$ are scaled by a progress weight $e_\tau$ peaking near $p_t$ above a positive floor (\cref{app:conditions}), keeping both immediate subgoals and full-task context accessible.

\paragraph{Local condition and progress supervision.}
Since compact tokens discard fine visual detail, $Q$ predicts normalized progress $p_t$ from $(Z^{\mathrm{H}}, Z_t^{\mathrm{R}})$ to center a 9-frame clip at $k_t$ among $T_D$ frames (clipped in \cref{eq:s_clip}), supervised against aligned progress $p_t^*$:
\begin{align}
  p_t &= \mathrm{Prog}(Z^{\mathrm{H}}, Z_t^{\mathrm{R}}) \in [0, 1], \qquad k_t = 1 + p_t(T_D - 1), \label{eq:prog} \\
  \mathcal{L}_{\mathrm{prog}} &= \ell_{\mathrm{s1}}\!\big(\mathrm{Prog}(Z^{\mathrm{H}}, Z_t^{\mathrm{R}}),\, p_t^*\big). \label{eq:loss_prog}
\end{align}
Cross-embodiment stability of $p_t$ is analyzed in \cref{app:progress}.
Masking out the demonstrator's hand in these 9 local frames (\cref{sec:guided}) restricts their VAE latents to scene and object appearance, leaving hand kinematics to the state and relation tokens.

\paragraph{Contact-weighted flow matching.}
We train the world model with flow matching~\cite{flowmatching}, weighting squared velocity errors over latent coordinates $u \in \mathcal{U}$ by proximity-based contact weights $w_u$:
\begin{equation}
  \mathcal{L}_v = \mathbb{E}\!\Big[\tfrac{1}{|\mathcal{U}|}\!\sum_{u \in \mathcal{U}} w_u\,\|\hat{v}_u - v_u\|_2^2\Big], \qquad w_u = 1 + \alpha H_u,
  \label{eq:loss_v}
\end{equation}
where $\hat{v}_u$ and $v_u$ are predicted and target flow velocities, $H \in [0, 1]^{|\mathcal{U}|}$ measures hand/gripper--object mask proximity, and $\alpha > 0$ emphasizes active contact regions.

\subsection{Progressive training}
\label{sec:guided}

Without explicit curriculum design, a video world model trained on paired demonstrations often ignores the cross-embodiment prompt and extrapolates future frames from robot history alone.
We therefore organize training into four stages incorporating four mechanisms (\cref{fig:train}b) that enforce prompt reliance, applying contact weighting (\cref{eq:loss_v}) whenever $\mathcal{L}_v$ is active.

\paragraph{Stage 1: adapting to visual prompts.}
We train the control branch $C$, LoRA adapters, and object-pair projection under $\mathcal{L}_v$ so that the world model learns to use the local frames and object-pair features before interaction tokens are introduced in Stage~3.
Two synchronized linear schedules carry out \emph{source transition} (gradually shifting prompts from paired robot videos to pure human videos) and \emph{progressive masking} (expanding hand masks from partial to complete coverage while subtracting object masks so held objects remain visible).
By the end of Stage~1, local frames contain no hand pixels, so all subsequent hand information must flow through the interaction tokens.

\paragraph{Stage 2: pretraining interaction tokens.}
With the world model frozen, we pretrain $Q$ and its five auxiliary heads under $\mathcal{L}_Q$ (\cref{eq:loss_q}) so that each token group carries well-grounded semantics before entering the control branch.

\paragraph{Stage 3: joint training and swapping.}
We jointly optimize $C$, LoRA, and $Q$ under
\begin{equation}
  \mathcal{L} = \mathcal{L}_v + \mathcal{L}_Q + \beta\,\mathcal{L}_{\mathrm{prog}} + \gamma\,\mathcal{L}_{\mathrm{align}} + \mathcal{L}_a,
  \label{eq:loss_total}
\end{equation}
where $\beta$ and $\gamma$ weight the progress (\cref{eq:loss_prog}) and alignment (\cref{eq:loss_align}) objectives, and $\mathcal{L}_a$ (\cref{eq:loss_action}) is an auxiliary action loss that encourages control-relevant structure in intermediate world-model features.
Because frame-synchronized pairs allow a model to copy hand motions without resolving which object is being manipulated, we apply \emph{demonstration swapping}: for a fraction of training samples, we replace the human prompt with another recording targeting the same object (placed on the opposite side of the table in half of the swaps) while keeping the robot trajectory fixed, forcing prediction to depend on target identity rather than absolute hand coordinates.
Finally, in \textbf{Stage~4}, we freeze the world model and train the standalone action head (\cref{sec:action}).

\subsection{Action head and inference}
\label{sec:action}

Rather than recovering actions from generated pixels, a lightweight head $\pi_\psi$ (detailed in \cref{app:action_head}) decodes horizon-$K$ end-effector poses and gripper openings $a_{t+1:t+K}$ per arm directly from observed-frame world-model features $F_t^{\mathrm{wm}}$, interaction tokens $(Z^{\mathrm{H}}, Z_t^{\mathrm{R}})$, and proprioceptive state $q_t$:
\begin{equation}
  \hat{a}_{t+1:t+K} = \pi_\psi\!\big(F_t^{\mathrm{wm}}, Z^{\mathrm{H}}, Z_t^{\mathrm{R}}, q_t\big), \qquad
  \mathcal{L}_a = \frac{1}{K}\sum_{k=1}^{K} \ell_{\mathrm{act}}\!\big(\hat{a}_{t+k}, a_{t+k}\big).
  \label{eq:loss_action}
\end{equation}
At deployment, the prompt video is segmented and tracked once offline to obtain object-pair features $R$, hand masks, and $Z^{\mathrm{H}}$.
In each closed-loop control step, the policy estimates $p_t$, selects the corresponding local clip, encodes the current robot views without synthesizing future RGB frames, and outputs actions with fixed parameters.

\subsection{Discussion}
\label{sec:discussion}

\paragraph{Comparison with replay and raw-video conditioning.}
\method sits between explicit trajectory replay and unconstrained raw-video conditioning.
Unlike trajectory replay, which executes test-time pose or motion estimates verbatim so minor tracking glitches fail immediately, \method amortizes off-the-shelf perception into training supervision whose noise averages out across the dataset, requiring only hand masks and object-pair features at deployment.
Unlike raw-video world action models that must infer target identity and grasp timing implicitly from pixels, \method supervises token semantics directly, improving sample efficiency.
Finally, because relation tokens capture relative goals (such as placing the cube onto the plate) rather than absolute coordinates, execution stays invariant when objects shift between scenes.

\section{Experiments}
\label{sec:exp}

We evaluate \method across three settings (\cref{sec:exp_main}), ablate its main design choices (\cref{sec:exp_abl}), and examine how performance scales with paired training data (\cref{sec:exp_further}).

\subsection{Experimental settings}
\label{sec:exp_setup}

\paragraph{Training protocol.}
To evaluate performance in the scarce paired-data regime, all methods follow the same three-stage protocol and differ only in initialization.
Each model starts from its official pretrained checkpoint, then undergoes main training on a shared corpus $\D$ of 2,027 H2R~\cite{human2robot} pairs, 2,000 RH20T~\cite{rh20t} pairs, and 360 simulated pairs ($\sim$4.4K pairs in total, excluding the two held-out benchmark tasks).
Before target-platform evaluation, every model receives identical platform-specific post-training: 4,000 steps on 43 RoboTwin~2.0 training tasks (50 trajectories per task paired with our recorded human videos) for simulation transfer, or 5,000 steps on 1 hour of teleoperated data for the physical robot.
Post-training contains no test-task data and is omitted on our demonstration-following benchmark (\cref{app:posttrain}).

\paragraph{Baselines.}
We compare against three groups of baselines (implementation details in \cref{app:baselines}).
Among \emph{video-conditioned} methods, since official weights are not released, we reimplement Vid2Robot~\cite{vid2robot}, HOST~\cite{host}, and Zero-WAM~\cite{zerowam} on our exact Wan2.2-TI2V-5B backbone and training budget so that only the demonstration conditioning differs; for Zero-WAM (pretrained on 74.2K synthesized pairs), we also reference its published RoboTwin~2.0 score.
Among \emph{language-conditioned} methods, $\pi_{0.5}$~\cite{pi05} and LingBot-VA~\cite{lingbotva} initialize from released weights, train on the robot trajectories of $\D$, and receive text instructions specifying objects, target locations, and step order.
As an internal \emph{control}, \method w/o supervision removes the five token prediction losses and Stage~2 pretraining while keeping the architecture identical.

\begin{table}[t]
  \centering
  \caption{\textbf{Success rate (\%) on seven unseen RoboTwin~2.0 tasks.} \ifdefined\meanonly Mean\else Mean $\pm$ SD\fi{} over 5 evaluation seeds, 100 rollouts per seed and task. Tasks: place object on scale, stamp seal, open microwave, move stapler to pad, place bread in basket, place empty cup, and stack three blocks.}
  \label{tab:robotwin}
  \ifdefined\meanonly
    \footnotesize
    \setlength{\tabcolsep}{4pt}
    \renewcommand{\arraystretch}{1.04}
    \renewcommand{\ms}[2]{#1}
  \else
    \wideTabFont
    \renewcommand{\ms}[2]{#1{\wideTabSDFont\,$\pm$\,#2}}
    \renewcommand{\arraystretch}{0.87}
    \setlength{\tabcolsep}{\wideTabSep}
  \fi
  \begin{tabularx}{\linewidth}{lCCcCCCCC}
    \toprule
    Method & Scale & Stamp & Microwave & Stapler & Bread & Cup & Stack-3 & Avg. \\
    \midrule
    $\pi_{0.5}$~\cite{pi05} & \ms{9.00}{2.45} & \ms{7.20}{2.28} & \ms{26.40}{5.27} & \ms{10.20}{5.02} & \ms{15.60}{3.65} & \ms{30.40}{4.34} & \ms{0.00}{0.00} & \ms{14.11}{1.40} \\
    LingBot-VA~\cite{lingbotva} & \ms{12.80}{3.03} & \ms{10.60}{2.41} & \ms{24.80}{6.91} & \ms{13.20}{4.49} & \ms{23.80}{2.28} & \ms{36.20}{2.39} & \ms{0.00}{0.00} & \ms{17.34}{1.38} \\
    Vid2Robot~\cite{vid2robot} & \ms{27.20}{3.90} & \ms{19.60}{2.70} & \ms{40.40}{6.73} & \ms{21.80}{5.89} & \ms{33.20}{7.16} & \ms{54.80}{3.63} & \ms{0.00}{0.00} & \ms{28.14}{1.85} \\
    Zero-WAM~\cite{zerowam} & \ms{16.80}{3.63} & \ms{36.20}{2.39} & \ms{53.40}{8.56} & \ms{64.20}{4.44} & \ms{26.40}{3.51} & \ms{77.20}{3.70} & \ms{3.00}{2.35} & \ms{39.60}{1.71} \\
    HOST~\cite{host} & \ms{21.40}{5.13} & \ms{41.80}{4.02} & \ms{52.20}{2.77} & \ms{63.40}{5.94} & \ms{37.60}{7.70} & \ms{83.60}{4.62} & \ms{1.60}{0.55} & \ms{43.09}{1.84} \\
    \midrule
    \method w/o supervision & \ms{24.60}{3.13} & \ms{22.40}{3.44} & \ms{46.60}{5.37} & \ms{42.80}{4.15} & \ms{25.80}{3.19} & \ms{66.20}{3.96} & \ms{4.60}{2.51} & \ms{33.29}{1.43} \\
    \rowcolor{rowtint}
    \textbf{\method} & \ms{\textbf{30.40}}{5.03} & \ms{\textbf{52.80}}{4.76} & \ms{\textbf{61.80}}{7.40} & \ms{\textbf{71.20}}{6.98} & \ms{\textbf{43.80}}{2.28} & \ms{\textbf{87.80}}{2.49} & \ms{\textbf{14.00}}{5.34} & \ms{\textbf{51.69}}{1.98} \\
    \bottomrule
  \end{tabularx}
\end{table}

\paragraph{Evaluations and implementation.}
We test across three benchmarks: (i) RoboTwin~2.0~\cite{robotwin2} following Zero-WAM's cross-task split~\cite{zerowam} (43 post-training and 7 unseen tasks), (ii) our 8-task simulated demonstration-following suite (2 tasks held out from all training), and (iii) a physical robot across 10 unseen manipulation tasks absent from post-training.
Every method is trained once.
Simulated evaluations average over 5 seeds, and each physical-robot task runs 20 trials across 5 seeds; hyperparameters, evaluation protocols, and task success criteria are detailed in \cref{app:hyperparams,app:data}.

\subsection{Main results}
\label{sec:exp_main}

\paragraph{Unseen tasks on RoboTwin~2.0.}
We record 2 bimanual human videos for each of the 50 RoboTwin~2.0 tasks and prompt every unseen task with one human video (or a text instruction for language baselines).
Across all 7 unseen tasks, \method ranks first with 51.7\% average success (\cref{tab:robotwin}; one-sided Wilcoxon test over the 7 tasks, $P<0.008$).
Text-conditioned baselines reach only 14.1\% ($\pi_{0.5}$) and 17.3\% (LingBot-VA, closely matching the 17.45\% reported by Zero-WAM on the same seven tasks), reflecting that text specifies the goal whereas video also demonstrates how to execute the motion.
Under the shared corpus $\D$, \method outperforms HOST by 8.6 points and our Zero-WAM reimplementation (39.6\%) by 12.1 points; it also exceeds Zero-WAM's published 46.95\% (evaluated with generated prompts over 3 seeds, compared with our recorded prompts and 5 seeds) by 4.7 points.
The margin is clearest on the three-step \emph{Stack-3} task, where language policies and Vid2Robot score 0.0\% while \method reaches 14.0\%, showing that explicit state and relation cues compound over longer horizons.

\paragraph{Physical robot evaluation.}
On a Tianji arm equipped with fixed and wrist cameras, we evaluate the 10 unseen tasks in \cref{tab:real} from randomized initial configurations using 5 newly recorded human demonstrations shared per task (50 demonstrations in total, $\sim$1.7\,h; text instructions for language baselines).
\method achieves 57.4\% average success, outperforming HOST by 14.0 points and Zero-WAM by 21.1 points; this margin is wider than in simulation because real human videos introduce greater variation in viewpoint, hand appearance, and pacing.
Gains are particularly pronounced on order-sensitive two-step tasks (\emph{Pl-Pu} and \emph{Pu-Gr}), where \method reaches 51\% and 46\% compared with 36\% and 26\% for HOST.
On finer dexterous and deformable tasks (stacking cups, standing a bottle, turning a pen, and folding a towel), \method sustains 40--55\% success versus 30--42\% for HOST, whereas Zero-WAM edges past HOST only on cup stacking (31\% \vs 30\%).

\paragraph{Demonstration-following benchmark.}
Because single-stage tasks can often be guessed from visible objects without attending closely to the prompt, our simulated benchmark tests prompt adherence across five splits (50 randomized scenes per seed, where grasping the wrong object or reversing the step order counts as failure): \emph{seen} (6 training tasks in novel layouts), \emph{new order} (held-out ``place cube, then pull plate,'' with only the reverse order seen in training), \emph{new combination} (held-out ``pull plate, then grasp cube,'' never paired during training), \emph{new target} (two cubes, with the video designating which cube to grasp and where to place it), and \emph{shuffled order} (reordering the steps of a two-step prompt).
We also report \emph{order accuracy} over completed two-step rollouts.

\pairtabs[0.485]{%
  \textbf{Success rate (\%) on one Tianji arm.} 20 trials $\times$ 5 seeds; 5 shared human demos per task. Pl-Pu: place cube then pull plate; Pu-Gr: pull plate then grasp cube; Ctrl.: \method w/o supervision.
}{tab:real}{%
  \scriptsize
  \setlength{\tabcolsep}{1.45pt}
  \renewcommand{\arraystretch}{1.05}
  \begin{tabularx}{\linewidth}{Yccccccc}
    \toprule
    Task & $\pi_{0.5}$ & \shortstack{LingBot-\\VA} & \shortstack{Vid2\\Robot} & \shortstack{Zero-\\WAM} & HOST & Ctrl. & \textbf{\method} \\
    \midrule
    grasp cup & 40 & 45 & 50 & 65 & 71 & 56 & \textbf{82} \\
    place cube & 30 & 26 & 36 & 46 & 59 & 44 & \textbf{71} \\
    push box & 21 & 30 & 30 & 47 & 55 & 49 & \textbf{66} \\
    pull plate & 25 & 24 & 34 & 41 & 50 & 45 & \textbf{67} \\
    Pl-Pu & 10 & 10 & 15 & 26 & 36 & 24 & \textbf{51} \\
    Pu-Gr & 0 & 6 & 11 & 15 & 26 & 16 & \textbf{46} \\
    stack cups & 12 & 14 & 20 & 31 & 30 & 26 & \textbf{50} \\
    stand bottle & 14 & 16 & 22 & 30 & 35 & 28 & \textbf{46} \\
    turn pen & 22 & 24 & 30 & 40 & 42 & 36 & \textbf{55} \\
    fold towel & 11 & 12 & 17 & 22 & 30 & 24 & \textbf{40} \\
    \midrule
    \rowcolor{rowtint}
    \textbf{Avg.} & 18.5 & 20.7 & 26.5 & 36.3 & 43.4 & 34.8 & \textbf{57.4} \\
    \bottomrule
  \end{tabularx}%
}{%
  \textbf{Benchmark success and order accuracy (\%).} Groups: seen, new order, new combination, new target, and shuffled order. Only seen tasks can be solved without the demo.
}{tab:follow}{%
  \scriptsize
  \setlength{\tabcolsep}{1.85pt}
  \renewcommand{\arraystretch}{1.66}
  \begin{tabularx}{\linewidth}{Yccccccc}
    \toprule
    Method & Seen & Order & Comb. & Target & Shuf. & Avg. & \shortstack{Ord.\\acc.} \\
    \midrule
    $\pi_{0.5}$~\cite{pi05} & 66.4 & 17.2 & 15.2 & 48.0 & 34.8 & 36.3 & 45.3 \\
    LingBot-VA~\cite{lingbotva} & 68.0 & 20.8 & 18.0 & 50.8 & 37.2 & 39.0 & 46.3 \\
    Vid2Robot~\cite{vid2robot} & 62.0 & 28.0 & 26.8 & 48.8 & 42.8 & 41.7 & 54.5 \\
    Zero-WAM~\cite{zerowam} & 67.2 & 36.0 & 29.6 & 55.2 & 53.6 & 48.3 & 59.7 \\
    HOST~\cite{host} & 70.8 & 45.2 & 43.2 & 61.2 & 53.2 & 54.7 & 72.7 \\
    \midrule
    \method w/o sup. & 69.2 & 24.0 & 22.0 & 53.2 & 41.2 & 41.9 & 66.3 \\
    \rowcolor{rowtint}
    \textbf{\method} & \textbf{72.0} & \textbf{51.2} & \textbf{48.8} & \textbf{66.0} & \textbf{55.2} & \textbf{58.6} & \textbf{80.0} \\
    \bottomrule
  \end{tabularx}%
}

\paragraph{Demonstration-following results.}
\method leads all five splits with 58.6\% average success, 3.9 points above HOST (\cref{tab:follow}).
Its advantage over HOST is narrowest on \emph{seen} tasks (1.2 points), where familiar routines suffice, and widens to 6.0 and 5.6 points on held-out \emph{new order} and \emph{new combination} splits where parsing the video is unavoidable (Zero-WAM slightly exceeds HOST on \emph{shuffled}, 53.6\% \vs 53.2\%).
Language-conditioned policies match video baselines on \emph{seen} tasks but fall below 21\% on both held-out splits, defaulting to memorized training orders despite explicit instructions.
\method also reaches 80.0\% step-order accuracy (+7.3 points over HOST): progress-aligned cropping helps HOST surpass whole-video baselines (Zero-WAM and Vid2Robot), yet raw pixels alone still leave target identity and hand state implicit.

\subsection{Ablation study}
\label{sec:exp_abl}

We ablate the main components of \method on our demonstration-following benchmark (\cref{tab:abl}), retraining each variant from the earliest affected stage.

\pairtabfig[0.49]{%
  \textbf{Benchmark ablations (\%).} Columns: average success, new-target success, and order accuracy. Each variant retrains from the earliest stage affected.
}{tab:abl}{%
  \footnotesize
  \setlength{\tabcolsep}{2.5pt}
  \renewcommand{\arraystretch}{0.95}
  \begin{tabularx}{\linewidth}{Yccc}
    \toprule
    Setting & Avg. & \shortstack{New\\target} & Order \\
    \midrule
    \rowcolor{rowtint}
    \textbf{Full model} & \textbf{58.6} & \textbf{66.0} & \textbf{80.0} \\
    \midrule
    w/o all interaction supervision & 41.9 & 53.2 & 66.3 \\
    w/o tokens for the world model & 51.9 & 58.0 & 68.3 \\
    w/o local frames & 55.6 & 62.8 & 74.9 \\
    \midrule
    w/o source transition and masking & 54.3 & 60.8 & 72.1 \\
    w/o demonstration swapping & 55.2 & 52.0 & 74.8 \\
    w/o contact-region weighting & 57.5 & 64.8 & 79.0 \\
    \midrule
    action head w/o world-model features & 49.8 & 56.0 & 67.1 \\
    action head w/o features and tokens & 43.4 & 47.2 & 55.6 \\
    \bottomrule
  \end{tabularx}%
}{%
  \vspace{2pt}\includegraphics[width=\linewidth]{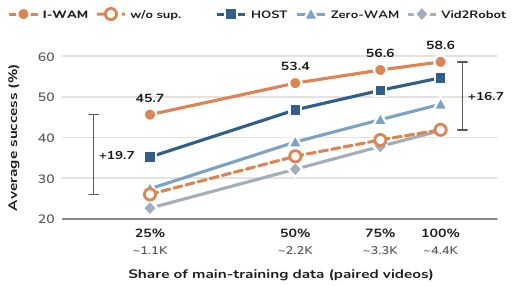}%
}{%
  \textbf{Benchmark average success \vs paired main-training data scale.} The performance margin of \method grows consistently as paired training videos shrink.
}{fig:scale}

\paragraph{Effect of interaction supervision.}
Removing the five auxiliary prediction losses while keeping the rest of the architecture unchanged reduces average success from 58.6\% to 41.9\% (a 16.7-point drop) and order accuracy from 80.0\% to 66.3\% (13.7 points).
The degradation is modest on \emph{seen} tasks (2.8 points), but severe wherever prompt grounding is critical: 27.2 points on \emph{new order}, 26.8 points on \emph{new combination}, 18.4 points on RoboTwin~2.0, and 22.6 points on the physical robot (\cref{tab:robotwin,tab:real}).
Notably, the unsupervised token bottleneck scores 41.9\%, trailing HOST (54.7\%): compressing prompts into compact tokens discards visual detail without recovering semantic structure unless explicit supervision shapes those tokens.

\paragraph{Conditioning branches and backbone features.}
Both conditioning streams contribute complementary information (\cref{tab:abl}): removing interaction tokens from the world model lowers average success by 6.7 points, while removing local demonstration frames lowers it by 3.0 points, reflecting the need to pair global task structure with fine local object appearance.
The action head likewise relies heavily on world-model representations: dropping intermediate world-model features lowers success to 49.8\%, and removing both features and tokens drops it further to 43.4\%.

\paragraph{Progressive training mechanisms.}
Each curriculum mechanism mitigates a distinct shortcut in paired training (\cref{tab:abl}).
Removing robot-to-human source transition and progressive hand masking costs 4.3 points by weakening cross-embodiment grounding.
Omitting demonstration swapping reduces overall success by 3.4 points and causes \emph{new target} success to fall sharply from 66.0\% to 52.0\%, confirming that swapping breaks coordinate copying across synchronized pairs.
Removing contact-region weighting causes a smaller 1.1-point drop, acting primarily as a precision regularizer around grasp transitions.

\subsection{Further analysis}
\label{sec:exp_further}

\paragraph{Paired-data scaling.}
To measure data efficiency under scarcer supervision, we uniformly subsample 75\%, 50\%, and 25\% of $\D$ across tasks and retrain each model from scratch for the same number of steps (\cref{fig:scale}).
As $\D$ shrinks from 100\% to 25\%, \method's margin over its unsupervised control widens from 16.7 to 19.7 points, and its lead over HOST grows from 3.9 to 10.4 points.
Dense per-frame supervision extracts far more learning signal from each paired recording: \method trained on 25\% of $\D$ (45.7\%) closely matches HOST trained on 50\% (46.8\%), yielding roughly a $2\times$ gain in paired-data efficiency.
Numeric scaling values, action-head details, and progress-sensitivity analyses appear in \cref{app:results}.

\section{Conclusion}
\label{sec:conclusion}

We introduced \method, a data-efficient framework for one-shot in-context imitation from human videos.
Rather than expecting a video world action model to infer manipulated entities, grasp timing, and spatial changes purely from pixel and action prediction, \method supervises structured region, hand-state, and relation tokens directly using automated labels from paired recordings, alongside a progressive curriculum that prevents prompt-ignoring shortcuts.
Trained on $\sim$4.4K paired human-robot videos with no additional robot trajectories, \method outperforms raw-video-conditioned baselines on unseen RoboTwin~2.0 tasks, physical-robot manipulation, and our demonstration-following benchmark under the protocols in \cref{sec:exp_setup}, with its advantage growing as paired data becomes scarcer.

Several limitations remain.
The fixed-slot interaction interface assumes a small number of trackable entities, so heavy occlusion, tool use, and deformable objects can make region and relation labels ambiguous, and deployment remains sensitive to errors in the hand masks and object-pair features.
Training also still depends on paired human-robot recordings to supply supervision targets; extending this supervision to unpaired human videos, potentially combined with few-shot online correction from failed rollouts, is an important direction for future work.
Evaluating bimanual physical-robot, mobile, and longer-horizon settings also remains open.
Code, pretrained weights, and benchmark data are publicly available via the project links above.

\FloatBarrier
\bibliographystyle{assets/plainnat}
\bibliography{main}

\vspace{1.4em}
\noindent\textcolor{fgcolor!25}{\rule{\linewidth}{0.6pt}}
\vspace{0.6em}

\beginappendix
\setcounter{figure}{0}
\setcounter{table}{0}
\setcounter{equation}{0}
\setcounter{algorithm}{0}
\renewcommand{\thefigure}{S\arabic{figure}}
\renewcommand{\thetable}{S\arabic{table}}
\renewcommand{\theequation}{S\arabic{equation}}
\renewcommand{\thealgorithm}{S\arabic{algorithm}}
\renewcommand{\theHfigure}{S\arabic{figure}}
\renewcommand{\theHtable}{S\arabic{table}}
\renewcommand{\theHequation}{S\arabic{equation}}
\renewcommand{\theHalgorithm}{S\arabic{algorithm}}
This appendix supplements the main paper.
\cref{app:notation} summarizes notation and figure naming conventions; \cref{app:method} provides architectural and algorithmic details; \cref{app:hyperparams} lists all hyperparameters; \cref{app:baselines} details the compared baselines; \cref{app:data} documents the datasets and evaluation protocols; and \cref{app:results} reports supplementary numerical results and progress sensitivity.
Tables, figures, and equations without the prefix~S belong to the main paper, while appendix items carry the prefix~S.

\section{Notation and naming}
\label{app:notation}

\cref{tab:s_notation} summarizes the main-paper notation.
Several figures use compact display labels relative to the text:
\begin{itemize}
  \item In \cref{fig:teaser}, \emph{Local visual context} refers to the progress-aligned local frames of \cref{sec:wm}.
  \item In \cref{fig:infer}, \emph{Frozen VAE~$E$} denotes the frozen video-VAE encoder, \emph{Appearance}, \emph{State}, and \emph{Geometry} correspond to the region, state, and relation tokens of \cref{tab:tokens}, and \emph{ControlNet~$C$} refers to the control branch~$C$.
  \item In \cref{fig:train}a, $Z_{\mathrm{reg}}, Z_{\mathrm{state}}, Z_{\mathrm{rel}}$ abbreviate the step-$\tau$ groups $Z_{\mathrm{reg},\tau}, Z_{\mathrm{state},\tau}, Z_{\mathrm{rel},\tau}$ (\cref{eq:tokens}), and $(dx, dy), \Delta(dx, dy)$ visualize the 2D centroid offset $d_{\tau ij}$ and its temporal change $\Delta d_{\tau ij}$ (\cref{eq:rel_target}).
  \item The unsupervised control appears as \emph{\method w/o supervision} (\cref{sec:exp_setup}, \cref{tab:robotwin}), \emph{Ctrl.} (\cref{tab:real}), \emph{\method w/o sup.} (\cref{tab:follow} and \cref{tab:s_methods,tab:s_scale}), \emph{w/o all interaction supervision} (\cref{tab:abl}), and \emph{w/o sup.} (\cref{fig:teaser,fig:scale}); all denote \method trained without the five auxiliary prediction losses and Stage~2 pretraining.
  \item The interaction state group consists of the binary opening token $g_{\tau h}$ for each active hand or gripper.
\end{itemize}

\begin{table}[t]
  \centering
  \caption{\textbf{Summary of notation.} \emph{Where} indicates the defining equation, table, or section in the main paper or appendix.}
  \label{tab:s_notation}
  \scriptsize
  \setlength{\tabcolsep}{2.5pt}
  \renewcommand{\arraystretch}{1.05}
  \begin{minipage}[b]{0.488\linewidth}
    \begin{tabularx}{\linewidth}[b]{@{}lYl@{}}
      \toprule
      Symbol & Meaning & Where \\
      \midrule
      \multicolumn{3}{@{}l}{\itshape Videos, datasets, and time} \\
      $D, O_t$ & human demo video; robot views to $t$ & \cref{sec:setup} \\
      $\D$ & paired main-training corpus ($\sim$4.4K) & \cref{sec:exp_setup} \\
      $\tau, T_D$ & sampled step; total frames of $D$ & \cref{sec:tokens,sec:wm} \\
      $\phi(\tau)$ & robot step aligned with human step $\tau$ & \cref{sec:tokens} \\
      \midrule
      \multicolumn{3}{@{}l}{\itshape Interaction tokens and supervision targets} \\
      $F_\tau$ & frozen video-VAE features at step $\tau$ & \cref{sec:tokens} \\
      $Z_\tau, Z$ & step-$\tau$ tokens; full-demo tokens & \cref{eq:tokens} \\
      $Z^{\mathrm{H}}, Z_t^{\mathrm{R}}$ & human-demo and robot-view tokens & \cref{sec:tokens} \\
      $\ell_{\tau i}, A_{\tau i}$ & localization and 3 appearance tokens & \cref{tab:tokens} \\
      $g_{\tau h}$ & opening token of hand/gripper $h$ & \cref{tab:tokens} \\
      $r_{\tau ij}, u_{\tau ij}$ & relative position and change tokens & \cref{tab:tokens} \\
      $M, N_h$ & entity slots ($M{=}6$); hands ($1$ or $2$) & \cref{sec:tokens} \\
      $M_{\tau i}, \bar{f}_{\tau i}$ & entity mask; mean region VAE feature & \cref{eq:app_target} \\
      $y_{\tau h}$ & binary open/closed label of hand $h$ & \cref{sec:tokens} \\
      $c_{\tau i}, d_{\tau ij}, \Delta d_{\tau ij}$ & centroid; offset; offset change & \cref{eq:rel_target} \\
      $R_\tau, R$ & scene-graph features~\cite{relateanything} & \cref{sec:tokens} \\
      \bottomrule
    \end{tabularx}
  \end{minipage}\hfill
  \begin{minipage}[b]{0.488\linewidth}
    \renewcommand{\arraystretch}{1.068}
    \begin{tabularx}{\linewidth}[b]{@{}lYl@{}}
      \toprule
      Symbol & Meaning & Where \\
      \midrule
      \multicolumn{3}{@{}l}{\itshape World model, progress, and contact} \\
      $C$ & control branch (10 copied blocks) & \cref{sec:wm} \\
      $p_t, p_t^*$ & predicted progress; aligned label & \cref{eq:prog,eq:loss_prog} \\
      $k_t$ & center frame of the 9-frame clip & \cref{eq:prog} and~\eqref{eq:s_clip} \\
      $e_\tau, s_\tau, e_{\min}, \sigma$ & weight, step pos., floor, width & \cref{eq:s_weight} \\
      $u, \mathcal{U}$ & latent coordinate; all coordinates & \cref{eq:loss_v} \\
      $H_u, w_u, \alpha, \rho_c$ & contact map, weight, strength, radius & \cref{eq:loss_v,app:labels} \\
      \midrule
      \multicolumn{3}{@{}l}{\itshape Action head and training losses} \\
      $F_t^{\mathrm{wm}}, q_t$ & observed world-model features; state & \cref{eq:loss_action} \\
      $\pi_\psi, K$ & action head; horizon ($K{=}3$ poses) & \cref{eq:loss_action} \\
      $\mathcal{L}_{\mathrm{loc}}\text{--}\mathcal{L}_{\mathrm{chg}}$ & five auxiliary token head losses & \cref{eq:loss_q} \\
      $\mathcal{L}_Q$ & sum of the five token losses & \cref{eq:loss_q} \\
      $\mathcal{L}_{\mathrm{align}}, \mathcal{L}_{\mathrm{prog}}$ & relation alignment; progress loss & \cref{eq:loss_align,eq:loss_prog} \\
      $\mathcal{L}_v, \mathcal{L}_a, \mathcal{L}$ & video, action, and Stage~3 losses & \cref{eq:loss_v,eq:loss_total,eq:loss_action} \\
      $\beta, \gamma$ & weights on $\mathcal{L}_{\mathrm{prog}}$ and $\mathcal{L}_{\mathrm{align}}$ & \cref{eq:loss_total} \\
      \bottomrule
    \end{tabularx}
  \end{minipage}
\end{table}

\section{Method details}
\label{app:method}

\subsection{Extractor \texorpdfstring{$Q$}{Q} and token layout}
\label{app:extractor}

\paragraph{Architecture.}
$Q$ is a 4-layer Transformer decoder with width~256, 8 attention heads, and feed-forward width~1,024 (pre-normalization, no dropout).
Its memory consists of the frozen Wan2.2~\cite{wan} VAE latents of the video (48 channels), average-pooled to an $8\times 12$ grid per latent frame and augmented with temporal and spatial positional embeddings.
Its learned queries comprise four tokens per entity slot (one localization token and three appearance tokens) and one opening token per hand slot, combined with a sampled-step embedding.
All queries across a video are decoded jointly so that tokens at one step attend across the full demonstration.
For each unordered pair $(i,j)$ with $i<j$, a two-layer MLP maps the tokens of entities $i$ and $j$ together with their projected object-pair feature to the relative-position and relative-change tokens.
$Q$ samples 16 evenly spaced steps over each demonstration.

\paragraph{Slots and empty slots.}
Slot~1 stores the hand (or gripper in a robot video); in bimanual recordings, slots~1 and~2 store the left and right hands/grippers.
The remaining slots store objects ordered by the time the hand first contacts them in the human demonstration, and paired robot objects inherit the slots of their matched human-video counterparts (\cref{app:labels}).
Videos containing fewer objects leave trailing slots unused: their learned queries still emit tokens that enter the world model, while their individual and pairwise supervision losses are masked out.

\paragraph{Token count and robot tokens.}
Each sampled step produces a fixed token count of $6\times 4 + N_h + 15\times 2$: 55 tokens for single-hand videos ($N_h=1$) and 56 for bimanual videos ($N_h=2$), giving 880 or 896 tokens in $Z^{\mathrm{H}}$ across 16 steps.
The layout follows the active platform (bimanual on RoboTwin~2.0; single-arm on the Tianji robot).
The same extractor $Q$ encodes current robot views into $Z_t^{\mathrm{R}}$ (\cref{sec:tokens,eq:loss_action}) with a learned source embedding distinguishing robot inputs; objects keep their matched slots so $\mathcal{L}_{\mathrm{align}}$ compares identical pairs across embodiments, skipping pairs absent on either side.

\subsection{Automatic labels}
\label{app:labels}

\paragraph{Segmentation, tracking, and cross-video matching.}
RAM++~\cite{rampp} proposes object categories on the first frame, Grounding DINO~\cite{gdino} localizes hands and objects, and SAM~2~\cite{sam2} tracks their masks at 5\,Hz along the original timeline (retaining the first and last frames).
Within each video, slots follow tracked IDs; across a human-robot pair, objects are matched by color and contour, leaving ambiguous robot objects unlabeled.

\paragraph{Supervision targets and contact heatmap.}
Region masks are pooled to the $8\times 12$ latent grid of~$Q$.
Appearance targets $\bar{f}_{\tau i}$ follow \cref{eq:app_target} on frozen VAE latents with stop-gradient, centroids $c_{\tau i}$ are image-normalized mask centroids, and $\Delta d_{\tau ij}$ is computed across consecutive masked steps.
Human hand-opening labels $y_{\tau h}$ are copied from the paired robot gripper state at $\phi(\tau)$ (and read directly on robot recordings).
The contact heatmap $H$ in \cref{eq:loss_v} is computed on the robot recording: pixels within radius $\rho_c$ of both the gripper mask and an object mask are marked as contact, smoothed with a Gaussian of radius $\rho_c$, normalized to $[0,1]$, and resized to the latent grid (unmasked frames use $H_u=0$).

\subsection{Temporal correspondence}
\label{app:align}

\begin{figure}[t]
  \centering
  \includegraphics[width=\linewidth]{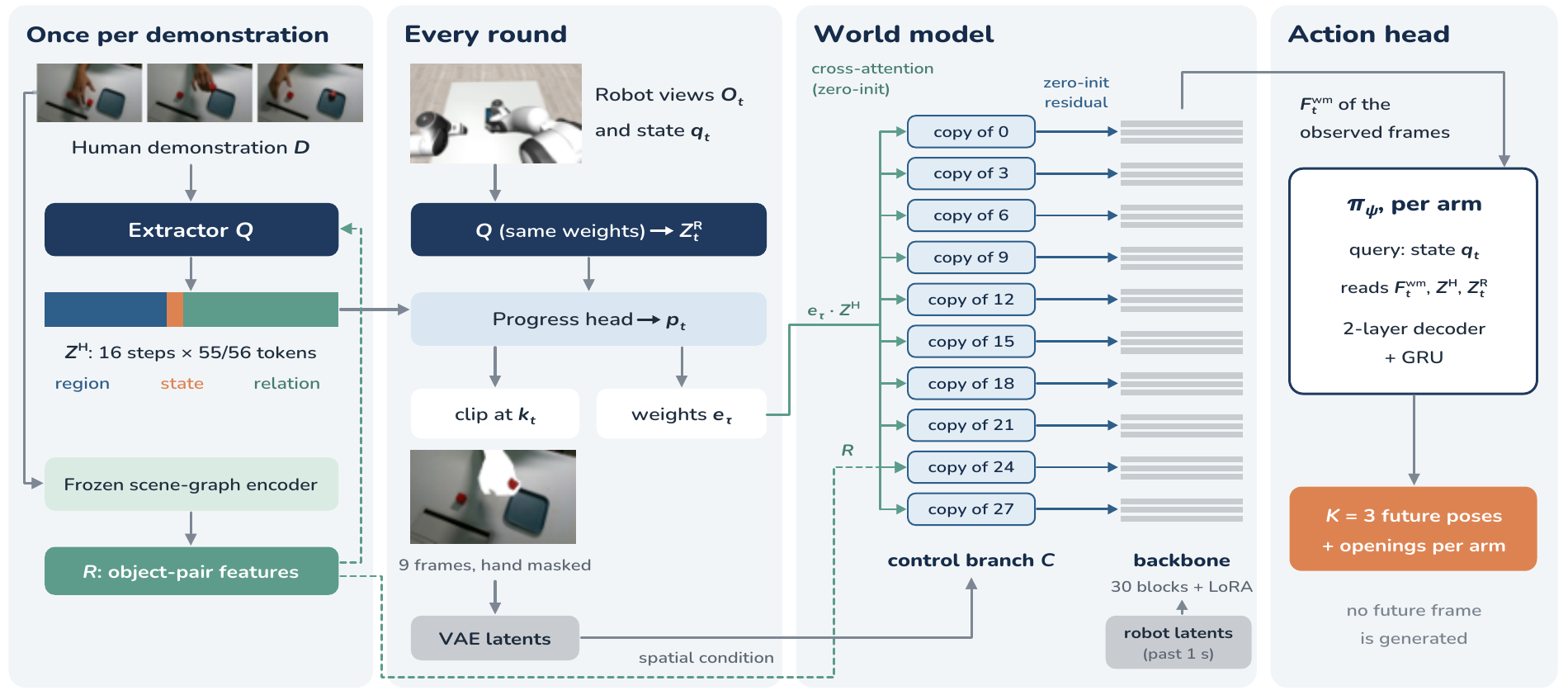}
  \caption{\textbf{Conditioning flow into the world action model.} Extractor~$Q$ encodes the human demonstration $D$ into $Z^{\mathrm{H}}$ once. At each control step, the progress head compares $Z^{\mathrm{H}}$ with current robot tokens $Z_t^{\mathrm{R}}$ to predict $p_t$ and select the local clip (\cref{eq:s_clip}). Progress-weighted tokens $e_\tau Z^{\mathrm{H}}$ and projected object-pair features~$R$ enter every block of control branch~$C$ via zero-initialized cross-attention, while the hand-masked clip enters~$C$ spatially. Residuals from~$C$ modulate the frozen backbone, and $\pi_\psi$ decodes actions from observed-frame features $F_t^{\mathrm{wm}}$, $(Z^{\mathrm{H}}, Z_t^{\mathrm{R}})$, and proprioceptive state~$q_t$.}
  \label{fig:s_cond}
\end{figure}

H2R~\cite{human2robot} records human and robot streams synchronously, so $\phi$ is the identity map.
RH20T~\cite{rh20t} and our simulated pairs are asynchronous; for these pairs, an offline aligner trained on H2R with temporal cycle consistency~\cite{tcc} and differentiable dynamic time warping~\cite{smoothdtw} estimates $\phi(\tau)$.
A correspondence is retained only when mapping forward to the robot video and back to the human video lands within 2 sampled steps of $\tau$; unretained steps receive no opening, progress, or alignment loss.
The aligner is used exclusively for training supervision, whereas test-time progress $p_t$ is predicted online (\cref{app:conditions}).

\subsection{Conditions and progress}
\label{app:conditions}

\cref{fig:s_cond} illustrates how the global and local conditioning streams enter the world model.

\paragraph{Global condition.}
The tokens $Z^{\mathrm{H}}$ across all 16 sampled steps and the projected object-pair features~$R$ enter each block of control branch~$C$ via zero-initialized cross-attention.
Tokens at step $\tau$ (with normalized demonstration position $s_\tau \in [0,1]$) are scaled by
\begin{equation}
  e_\tau = e_{\min} + (1 - e_{\min})\exp\!\left(-\frac{(s_\tau - p_t)^2}{2\sigma^2}\right),
  \label{eq:s_weight}
\end{equation}
where $\sigma$ controls the width of the emphasized window around $p_t$ and the positive floor $e_{\min} > 0$ preserves full-demonstration context.

\paragraph{Progress head and local clip.}
$\mathrm{Prog}$ in \cref{eq:prog} pools the tokens of each sampled demonstration step and the current robot views, cross-attends from the robot summary to the 16 step summaries, and maps the concatenated summaries to $p_t \in [0,1]$ via an MLP and sigmoid, supervised by the aligned normalized human position $p_t^*$.
The local clip extracts 9 consecutive demonstration frames (3 VAE latent frames) centered at
\begin{equation}
  k_t = \operatorname{clip}\!\left(\operatorname{round}\!\left(1 + p_t(T_D - 1)\right),\, 5,\, T_D - 4\right),
  \label{eq:s_clip}
\end{equation}
repeating the final frame if $T_D < 9$.
Hand pixels inside the clip are replaced with a constant fill using the hand mask minus object masks so held objects remain visible (\cref{fig:train}b), and the resulting VAE latents enter~$C$ spatially through its patch embedding.
During Stage~1 (before $Q$ is trained), the clip is indexed using $\phi$ rather than $p_t$.

\subsection{Training stages}
\label{app:stages}

\begin{table}[t]
  \centering
  \caption{\textbf{Training stages and post-training schedule.} Backbone: Wan2.2-TI2V-5B with rank-16 LoRA; all weights remain fixed at test time. Platform post-training is detailed in \cref{app:posttrain}.}
  \label{tab:s_stages}
  \scriptsize
  \setlength{\tabcolsep}{3.5pt}
  \renewcommand{\arraystretch}{1.10}
  \begin{tabularx}{\linewidth}{@{}p{0.15\linewidth}p{0.16\linewidth}p{0.13\linewidth}p{0.18\linewidth}Yr@{}}
    \toprule
    Stage & Trained & Frozen & Losses & Data and schedules & Steps \\
    \midrule
    1: Visual prompt adaptation & $C$, LoRA, object-pair projection & backbone, VAE, text enc.\ ($Q$ unused) & $\mathcal{L}_v$ & $\D$; source transition and progressive masking over first 1,500 steps; clip via $\phi$ & 9,274 \\
    2: Token pretraining & $Q$, five auxiliary heads & world model & $\mathcal{L}_Q$ & human videos and robot recordings of $\D$ & 3,000 \\
    3: Joint training & $C$, LoRA, $Q$, heads, proj., $\pi_\psi$ & backbone, VAE, text encoder & $\mathcal{L}_v + \mathcal{L}_Q + \mathcal{L}_a$\newline $+\,\beta\mathcal{L}_{\mathrm{prog}} + \gamma\mathcal{L}_{\mathrm{align}}$ & $\D$; demonstration swapping on 25\% of eligible samples; clip via $p_t$ & 47,000 \\
    4: Action head & $\pi_\psi$ & world model, $Q$ & $\mathcal{L}_a$ & robot recordings of $\D$ & 20,000 \\
    \midrule
    Post-train (RoboTwin~2.0) & same as Stage~3 & same as Stage~3 & same as Stage~3 & 43 tasks $\times$ 50 trajs., paired with recorded human videos & 4,000 \\
    Post-train (Real robot) & $C$, LoRA, $\pi_\psi$ & backbone, VAE, $Q$ & $\mathcal{L}_v+\mathcal{L}_a$ & 1\,h teleoperated data; each episode prompted by another same-task episode & 5,000 \\
    \bottomrule
  \end{tabularx}
\end{table}

\cref{tab:s_stages} summarizes the updated modules, losses, data schedules, and step counts of every training stage; contact weighting (\cref{eq:loss_v}) is active whenever $\mathcal{L}_v$ is computed.
In \textbf{Stage~1}, two linear schedules run over the first 1,500 steps: \emph{source transition} lowers the robot-to-human local-frame ratio from 10:1 to 0:1, while \emph{progressive masking} expands the hand mask from wrist toward fingertips so fingers near objects are masked last; after step 1,500, local frames are exclusively human with fully masked hands.
In \textbf{Stage~3}, interaction tokens join object-pair features inside the cross-attention layers of~$C$, clip selection switches to predicted progress $p_t$, and demonstration swapping applies to one quarter of eligible two-object samples (placing the target on the opposite side of the table in half of the swaps); $\mathcal{L}_a$ trains $\pi_\psi$ jointly from Stage~3 onward.
In \textbf{Stage~4}, the world model and $Q$ are frozen while $\pi_\psi$ continues training under $\mathcal{L}_a$.

\subsection{Action head and inference}
\label{app:action_head}

\paragraph{Architecture and loss.}
The action head $\pi_\psi$ decodes each arm independently.
Each arm query encodes proprioceptive state $q_t$ (end-effector translation relative to frame~1, 6D rotation, gripper opening, 7 joint positions, and 7 joint velocities, with availability flags for unmeasured fields) and attends via a 2-layer Transformer decoder (width~256, 8 heads, feed-forward width~1,024) over memory containing $F_t^{\mathrm{wm}}$ (3,072-dimensional world-model hidden states on observed frames pooled to $2\times 2$ cells per view) plus $Z^{\mathrm{H}}$ and $Z_t^{\mathrm{R}}$, tagged by modality, view, and positional embeddings.
A GRU aggregates decoder outputs over time, and linear projections predict $K=3$ relative future end-effector poses (translation and rotation vector) and gripper openings per arm.
$\mathcal{L}_a$ combines Smooth-$\ell_1$ pose regression and binary cross-entropy on gripper openings against measured robot trajectories.
\cref{alg:infer} summarizes one closed-loop test episode: $D$ is encoded once offline, and each control cycle performs a single forward pass of~$Q$ and the world model over observed frames without synthesizing future pixels.

\begin{tcolorbox}[enhanced,frame hidden,colback=titlegray!70,arc=8pt,
  left=9pt,right=9pt,top=6pt,bottom=6pt,before skip=5pt,after skip=5pt]
  \refstepcounter{algorithm}\label{alg:infer}%
  {\small{\sffamily\fontseries{b}\selectfont\flatroundbox[1.04][0.84]{Algorithm~\thealgorithm}}\hspace{0.5em}\textbf{Closed-loop deployment of \method for one episode.} All parameters remain fixed at test time.\par}
  \vspace{2.5pt}
  {\footnotesize\renewcommand{\arraystretch}{1.08}%
  \begin{tabularx}{\linewidth}{@{}rY@{}}
    \toprule
    \multicolumn{2}{@{}l}{\textbf{Require:} human demonstration video $D$; fixed model parameters $(Q, C, \text{world model}, \pi_\psi)$} \\
    \midrule
    1: & Segment and track hands and objects in $D$ once; extract object-pair features $R$ and hand masks. \\
    2: & Encode global demonstration tokens $Z^{\mathrm{H}} \leftarrow Q(D)$ at 16 evenly sampled steps. \\
    3: & \textbf{repeat} \\
    4: & \quad Observe current multi-view robot frames $O_t$ and proprioceptive state $q_t$. \\
    5: & \quad Compute robot tokens $Z_t^{\mathrm{R}} \leftarrow Q(O_t)$ and estimate normalized progress $p_t \leftarrow \mathrm{Prog}(Z^{\mathrm{H}}, Z_t^{\mathrm{R}})$. \\
    6: & \quad Select the 9-frame local demonstration clip around $k_t$ (\cref{eq:s_clip}) and mask out hand pixels. \\
    7: & \quad Run the world model on observed frames conditioned on $e_\tau$-weighted $Z^{\mathrm{H}}$, $R$, and the masked clip; read $F_t^{\mathrm{wm}}$. \\
    8: & \quad Decode $\hat{a}_{t+1:t+K} \leftarrow \pi_\psi(F_t^{\mathrm{wm}}, Z^{\mathrm{H}}, Z_t^{\mathrm{R}}, q_t)$ and execute the $K$ poses through the robot controller. \\
    9: & \textbf{until} the task succeeds or the episode time limit is reached. \\
    \bottomrule
  \end{tabularx}}
\end{tcolorbox}

\section{Hyperparameters}
\label{app:hyperparams}

\cref{tab:s_hyper} lists all architectural and optimization hyperparameters of \method.
Video-conditioned baselines sharing our Wan2.2-TI2V-5B backbone use identical optimizer settings, batch size, hardware, and step counts.

\begin{table}[t]
  \centering
  \caption{\textbf{Hyperparameters of \method.} Shared across main training and platform post-training unless noted.}
  \label{tab:s_hyper}
  \scriptsize
  \setlength{\tabcolsep}{3pt}
  \renewcommand{\arraystretch}{1.04}
  \begin{minipage}[b]{0.488\linewidth}
    \begin{tabularx}{\linewidth}[b]{@{}lY@{}}
      \toprule
      Item & Value \\
      \midrule
      \multicolumn{2}{@{}l}{\itshape World model} \\
      Backbone & Wan2.2-TI2V-5B, 30 blocks, width 3,072 \\
      Control branch $C$ & copies of blocks $0, 3, \dots, 27$ (10 blocks) \\
      LoRA adapters & rank 16, scale 16 \\
      Video resolution & $480\times 832$; past 1\,s in, next 4\,s predicted \\
      Text prompt & one fixed sentence for all samples \\
      \midrule
      \multicolumn{2}{@{}l}{\itshape Extractor $Q$ and conditions} \\
      Architecture & 4 layers, width 256, 8 heads, FFN 1,024 \\
      Slots $M$ / grid & 6 entity slots / $8\times 12$ per latent frame \\
      Sampled steps & 16 evenly spaced steps of $D$ \\
      Local clip & 9 frames, hand masked \\
      Progress weights & $e_{\min}=0.25$, $\sigma=0.2$ \\
      Contact radius $\rho_c$ & 0.05 of image width \\
      \midrule
      \multicolumn{2}{@{}l}{\itshape Loss weights} \\
      Contact strength & $\alpha=3$ \\
      $\beta, \gamma$ & $0.25$ (progress), $0.1$ (alignment) \\
      $\mathcal{L}_Q, \mathcal{L}_a$ weights & $1, 1$ (\cref{eq:loss_total}) \\
      \bottomrule
    \end{tabularx}
  \end{minipage}\hfill
  \begin{minipage}[b]{0.488\linewidth}
    \renewcommand{\arraystretch}{1.08}
    \begin{tabularx}{\linewidth}[b]{@{}lY@{}}
      \toprule
      Item & Value \\
      \midrule
      \multicolumn{2}{@{}l}{\itshape Optimization (Stages 1--3 and post-training)} \\
      Optimizer & AdamW, weight decay $0.01$ \\
      Learning rates & $C$: $10^{-5}$; LoRA: $5{\times}10^{-6}$; $Q$/heads: $2{\times}10^{-6}$ \\
      Stage 2 LR & $10^{-4}$ ($Q$ and auxiliary heads) \\
      LR schedule & 500 warm-up steps, cosine decay to $0.1\times$ \\
      Gradient clip & $1.0$ \\
      Batch size & 24 clips (8 GPUs $\times$ 3) \\
      Main steps & 9,274 / 3,000 / 47,000 (Stages 1--3) \\
      Stage 1 schedules & first 1,500 steps; robot:human $10{:}1 \to 0{:}1$ \\
      Demo swapping & 25\% of eligible Stage~3 samples \\
      Post-training & 4,000 steps (RoboTwin~2.0), 5,000 (real) \\
      \midrule
      \multicolumn{2}{@{}l}{\itshape Action head $\pi_\psi$ and hardware} \\
      Architecture & 2-layer decoder (width 256, 8 heads) + GRU \\
      Outputs & $K=3$ relative poses and openings per arm \\
      Optimizer & AdamW, LR $10^{-4}$, weight decay $10^{-3}$ \\
      Grad clip / batch & $2.0$ / 8 sequences of 32 steps (Stage~4) \\
      Steps / hardware & 20,000 (Stage~4) / 8 H800 GPUs \\
      \bottomrule
    \end{tabularx}
  \end{minipage}
\end{table}

\section{Compared methods}
\label{app:baselines}

\begin{table}[t]
  \centering
  \caption{\textbf{Configuration of compared methods.} Vid2Robot, HOST, and Zero-WAM are reimplemented on our exact Wan2.2-TI2V-5B backbone. Every method sees the same main-training data and identical platform post-training steps.}
  \label{tab:s_methods}
  \footnotesize
  \setlength{\tabcolsep}{4pt}
  \renewcommand{\arraystretch}{1.06}
  \begin{tabularx}{\linewidth}{lcccY}
    \toprule
    Method & Initialization & Test input & Main training & Updated in post-training \\
    \midrule
    $\pi_{0.5}$~\cite{pi05} & released weights & text instruction & robot trajs.\ of $\D$ & same as main training \\
    LingBot-VA~\cite{lingbotva} & released weights & text instruction & robot trajs.\ of $\D$ & same as main training \\
    Vid2Robot~\cite{vid2robot} & Wan2.2-TI2V-5B & human video & $\D$ & $C$, LoRA, action head \\
    HOST~\cite{host} & Wan2.2-TI2V-5B & human video & $\D$ & $C$, LoRA, progress head, action head \\
    Zero-WAM~\cite{zerowam} & Wan2.2-TI2V-5B & human video & $\D$ & LoRA, action head \\
    \midrule
    \method w/o sup. & Wan2.2-TI2V-5B & human video & $\D$ & same as \method \\
    \rowcolor{rowtint}
    \textbf{\method} & Wan2.2-TI2V-5B & human video & $\D$ & see \cref{tab:s_stages} \\
    \bottomrule
  \end{tabularx}
\end{table}

\cref{tab:s_methods} summarizes the initialization, test-time input, main-training corpus, and post-trained parameters of every evaluated method.

\paragraph{Video-conditioned baselines.}
Vid2Robot~\cite{vid2robot}, HOST~\cite{host}, and Zero-WAM~\cite{zerowam} start from Wan2.2-TI2V-5B and share our LoRA configuration, action head $\pi_\psi$, corpus $\D$, demonstration swapping, step counts, batch size, and hardware, differing only in how the human video conditions the world model:
\emph{Vid2Robot} encodes the full demonstration via the VAE and lets $C$ cross-attend to it under its cross-embodiment alignment losses;
\emph{HOST} predicts robot progress within the demonstration, crops a window of unmasked demonstration frames around that progress, and feeds the window to~$C$; and
\emph{Zero-WAM} prepends the VAE latents of the entire human video to the backbone's input sequence.

\paragraph{Language-conditioned baselines and unsupervised control.}
$\pi_{0.5}$~\cite{pi05} and LingBot-VA~\cite{lingbotva} (a world action model also based on Wan2.2) initialize from released checkpoints and train for 50K steps on the robot trajectories of $\D$ with text instructions specifying target objects, goal locations, and step order (\eg, ``Pull the plate toward you, then place the red cube on it''; naming both cube and plate on \emph{new target}, and using benchmark instructions on RoboTwin~2.0).
The control \emph{\method w/o supervision} removes the five auxiliary token prediction losses and Stage~2 pretraining while keeping tokens, progress supervision, relation alignment, and all other components unchanged.

\section{Data and evaluation protocols}
\label{app:data}

\subsection{Main-training data and post-training}
\label{app:posttrain}

The shared main-training corpus $\D$ contains $\sim$4.4K human-robot pairs: 2,027 synchronous H2R~\cite{human2robot} pairs ($\sim$8.1\,h), 2,000 RH20T~\cite{rh20t} pairs aligned offline (\cref{app:align}), and 360 simulated pairs obtained by re-executing H2R robot tasks in our simulator paired with the matching H2R human videos.
Both held-out benchmark tasks (\cref{app:benchmark}) are completely excluded from $\D$, including both their H2R recordings and simulated pairs.

Before target-platform testing, every method undergoes identical platform post-training (\cref{tab:s_stages,tab:s_methods}):
\begin{itemize}
  \item \textbf{RoboTwin~2.0.} 50 trajectories for each of the 43 training tasks (2,150 trajectories total), each paired with one of our two recorded human videos of that task, trained for 4,000 steps (\method continues the Stage~3 objective).
  \item \textbf{Physical robot.} 1\,h of teleoperated trajectories covering tasks disjoint from the 10 test tasks, trained for 5,000 steps; each trajectory is prompted by another teleoperated episode of the same task (gripper serving as hand). \method optimizes $\mathcal{L}_v + \mathcal{L}_a$ with $Q$ frozen, and video baselines receive the same robot prompts.
\end{itemize}
Because our demonstration-following benchmark runs in the same simulator and camera setup as the 360 simulated pairs, \cref{tab:follow,tab:abl,fig:scale} evaluate main-training checkpoints directly without post-training.

\subsection{Recorded human videos and RoboTwin~2.0 protocol}
\label{app:robotwin_proto}

All test-time human prompts were recorded by the authors: 2 bimanual demonstrations for each of the 50 RoboTwin~2.0 tasks (100 videos), 5 single-arm demonstrations for each of the 10 physical-robot tasks (50 videos), and 70 demonstration prompts for our simulated benchmark (\cref{app:benchmark}).
On RoboTwin~2.0~\cite{robotwin2}, we adopt Zero-WAM's cross-task split~\cite{zerowam} (43 post-training and 7 unseen test tasks; \cref{tab:robotwin}).
Each unseen task is prompted with one recorded human video shared across all 5 evaluation seeds, with 100 rollouts per seed and task (500 rollouts per table cell).

\subsection{Demonstration-following benchmark}
\label{app:benchmark}

\pairtabs[0.545]{%
  \textbf{Benchmark tasks and splits.} Eight tasks across five splits. \emph{Put on plate}: released on plate; \emph{grasp and hold}: held in gripper.
}{tab:s_bench}{%
  \scriptsize
  \setlength{\tabcolsep}{3pt}
  \renewcommand{\arraystretch}{1.05}
  \begin{tabularx}{\linewidth}{@{}p{0.175\linewidth}p{0.405\linewidth}Y@{}}
    \toprule
    Split & Tasks & What demo decides \\
    \midrule
    Seen & (1) cube on plate; (2) pen on plate; (3) push box; (4) pull plate; (5) pull then cube; (6) both cubes & layouts only \\
    New order & cube on plate, then pull plate (held out) & step order (reverse of~(5)) \\
    New comb. & pull plate, then grasp and hold cube (held out) & novel skill pair \\
    New target & task~(1) with 2 cubes and 2 plates & cube--plate pairing \\
    Shuffled & task~(6), red \& green cubes & which cube first \\
    \bottomrule
  \end{tabularx}%
}{%
  \textbf{Real-robot success criteria (\cref{tab:real}).} Wrong step order counts as failure on \emph{Pl-Pu} and \emph{Pu-Gr}.
}{tab:s_real_crit}{%
  \scriptsize
  \setlength{\tabcolsep}{2.5pt}
  \renewcommand{\arraystretch}{1.11}
  \begin{tabularx}{\linewidth}{@{}lY@{}}
    \toprule
    Task & Success criterion \\
    \midrule
    Grasp cup & lifted $\ge 5$\,cm and held for 2\,s \\
    Place cube & rests on plate after release \\
    Push box & ends inside the marked zone \\
    Pull plate & moves $\ge 10$\,cm toward robot \\
    Pl-Pu & place cube, then pull plate \\
    Pu-Gr & pull plate, then lift cube $\ge 5$\,cm \\
    Stack cups & 3 cups stacked, standing 3\,s \\
    Stand bottle & within $15^\circ$ of vertical for 2\,s \\
    Turn pen & upright in holder for 2\,s \\
    Fold towel & folded in half inside box \\
    \bottomrule
  \end{tabularx}%
}

\cref{tab:s_bench} lists the 8 benchmark tasks and 5 evaluation splits constructed from the object set of our simulated pairs (red and green cubes, blue and orange plates, a box, and a pen).
Six tasks appear in main training and two are held out completely; only \emph{seen} can be inferred from the scene alone, while the remaining four splits require reading the prompt.
Each evaluation seed fixes 50 randomized scenes per split (splitting \emph{seen} into 8 or 9 scenes per task) with object positions, object yaw ($\pm 7^\circ$), and camera yaw ($\pm 7^\circ$) drawn using seeds disjoint from training, ensuring identical scenes across methods.
Each task, cube-plate choice, and shuffled order has 5 recorded human videos (selected by seed), while language baselines receive the matching scene instruction.

Success is evaluated directly from simulator state:
\emph{put on the plate} requires the released object to rest within 2.5\,cm of the plate target;
\emph{push the box} requires gripper contact, $\ge 8$\,cm displacement, and final error within 4\,cm;
\emph{pull the plate} requires $\ge 7$\,cm displacement and final error within 3\,cm; and
\emph{grasp and hold} requires lifting the cube $\ge 5$\,cm above the table for 1\,s.
Two-step tasks succeed only if both steps succeed in the demonstrated order; acting on the wrong object, reversing order, or exceeding the time limit (30\,s single-step, 60\,s two-step) counts as failure.
\emph{Order accuracy} measures the fraction of completed two-step rollouts (across all splits) executed in the demonstrated order.

\subsection{Physical robot protocol and statistical test}
\label{app:real_robot}

Real-world evaluations use a single Tianji arm with fixed and wrist cameras (\cref{sec:exp_main}); \cref{tab:s_real_crit} defines the success criterion for each of the 10 unseen tasks.
All video-conditioned methods share the same 5 newly recorded human demonstrations per task (50 videos total, $\sim$1.7\,h), while language baselines receive one text instruction per task.
``20 trials $\times$ 5 seeds'' in \cref{tab:real} corresponds to 20 randomized initial tabletop layouts inside a marked workspace repeated for each of the 5 demonstrations (100 trials per cell), shared identically across methods, with a 60\,s limit for single-step tasks and 120\,s for two-step tasks.

For RoboTwin~2.0 (\cref{sec:exp_main}), we apply a one-sided Wilcoxon signed-rank test against each baseline separately across the mean success rates of the 7 unseen tasks.
With $n=7$ tasks, the minimum attainable $P$-value is $1/2^7 = 1/128 = 0.0078125$, achieved whenever \method outperforms a baseline on all 7 tasks ($P < 0.008$).

\section{Additional results}
\label{app:results}

\pairtabs[0.50]{%
  \textbf{Paired-data scaling values (\cref{fig:scale}).} Mean benchmark success (\%) over 5 seeds; the 100\% column matches \cref{tab:follow}.
}{tab:s_scale}{%
  \footnotesize
  \setlength{\tabcolsep}{3.5pt}
  \renewcommand{\arraystretch}{1.06}
  \begin{tabularx}{\linewidth}{Yrrrr}
    \toprule
    Method & 25\% & 50\% & 75\% & 100\% \\
    \midrule
    Vid2Robot~\cite{vid2robot} & 22.6 & 32.3 & 37.8 & 41.7 \\
    Zero-WAM~\cite{zerowam} & 27.4 & 38.9 & 44.4 & 48.3 \\
    HOST~\cite{host} & 35.3 & 46.8 & 51.7 & 54.7 \\
    \method w/o sup. & 26.0 & 35.4 & 39.4 & 41.9 \\
    \rowcolor{rowtint}
    \textbf{\method} & \textbf{45.7} & \textbf{53.4} & \textbf{56.6} & \textbf{58.6} \\
    \bottomrule
  \end{tabularx}%
}{%
  \textbf{Sensitivity to progress estimation on our benchmark.} Mean absolute progress error and average success (\%) over 5 seeds.
}{tab:s_prog}{%
  \footnotesize
  \setlength{\tabcolsep}{4pt}
  \renewcommand{\arraystretch}{1.30}
  \begin{tabularx}{\linewidth}{Yrr}
    \toprule
    Progress source & MAE & Avg.\ (\%) \\
    \midrule
    \rowcolor{rowtint}
    Estimated $p_t$ (\method) & 0.070 & 58.6 \\
    Ground-truth label $p_t^*$ & 0.000 & 61.8 \\
    Shifted $p_t + 0.1$ & 0.120 & 49.2 \\
    Shifted $p_t - 0.1$ & 0.106 & 51.8 \\
    \bottomrule
  \end{tabularx}%
}

\subsection{Paired-data scaling values}
\label{app:scaling_vals}

\cref{tab:s_scale} reports the exact mean benchmark success rates plotted in \cref{fig:scale}.
Subsets of 25\%, 50\%, and 75\% of $\D$ are sampled uniformly across tasks, and every model is retrained from scratch for the same number of optimization steps.

\subsection{Action head ablations}
\label{app:action_abl}

As shown in \cref{tab:abl}, replacing observed-frame world-model features $F_t^{\mathrm{wm}}$ in $\pi_\psi$ with $2\times 2$-pooled VAE latents of the current robot views lowers benchmark success from 58.6\% to 49.8\% (and order accuracy from 80.0\% to 67.1\%).
Removing interaction tokens as well (so $\pi_\psi$ attends directly to demonstration VAE latents, forming a matched-size visual behavior-cloning policy) further lowers success to 43.4\% and order accuracy to 55.6\%.
Training the world model to predict future robot dynamics thus produces substantially more control-informative intermediate features than raw VAE latents.

\subsection{Progress estimation across embodiments}
\label{app:progress}

At deployment, $p_t$ is predicted online from the human demonstration tokens $Z^{\mathrm{H}}$ and current robot tokens $Z_t^{\mathrm{R}}$.
Three design choices prevent brittle dependence on exact progress timing: (i)~$p_t$ operates on relation-aligned tokens (\cref{eq:loss_align}), (ii)~the local clip spans a 9-frame temporal window (\cref{eq:s_clip}), and (iii)~the global condition retains all 16 demonstration steps above floor $e_{\min}=0.25$ (\cref{eq:s_weight}).
\cref{tab:s_prog} quantifies this robustness on our benchmark: online estimation achieves 0.070 mean absolute error and 58.6\% success (within 3.2 points of oracle ground-truth progress $p_t^*$), while artificial shifts of $\pm 0.1$ degrade success gracefully to 49.2\% and 51.8\%.

\end{document}